%% file: main.tex
\documentclass[a4paper,10pt]{article}
\usepackage[authoryear, round]{natbib}
\setcitestyle{notesep={; }}
\usepackage{amsmath,amssymb,amsthm,mathtools}
\usepackage{dsfont}
\usepackage{newtxtext,newtxmath}
\usepackage{algorithm}
\usepackage[noend]{algpseudocode}
\usepackage[textwidth=5.5in,textheight=9in]{geometry}
\usepackage{hyperref}
\usepackage{url}
\usepackage{tikz}
\usetikzlibrary{
	positioning,
	shapes.geometric,
	calc,
	arrows.meta,
	backgrounds,
	fit,
	}

\definecolor{blue}{HTML}{4c72b0}
\definecolor{orange}{HTML}{dd8452}
\definecolor{gray}{HTML}{929292}

\usepackage{authblk}
\usepackage{booktabs,multirow}
\newcommand{\bftab}{\fontseries{b}\selectfont}
\usepackage{subcaption}

\newtheorem{lemma}{Lemma}
\newtheorem{proposition}{Proposition}

\newtheorem{remark}{Remark}

\algrenewcommand\algorithmicrequire{\textbf{Input:}}
\algrenewcommand\algorithmicensure{\textbf{Output:}}

\newcommand{\underRevision}[1]{
	#1
	}

\title{BBQ: Regularizing Binary Scalar Quantization
		\\
		via Batch Normalization}
\author[1,2]{Takashi Morita\thanks{tmorita@alum.mit.edu}}
\affil[1]{Academy of Emerging Sciences, Chubu University}
\affil[2]{Institute for Advanced Research, Nagoya University}
\begin{document}
\maketitle

\begin{abstract}
Representing continuous-valued data with compact symbolic features is essential for discrete generative modeling.
Binary scalar quantization offers a simple and highly interpretable feature representation with each latent channel encoded by a binary value ($\pm 1$).
However, previous studies have found that it requires the aid of an auxiliary regularization loss, which introduces additional complexity compared to finer-grained quantization.
This study introduces a simple yet effective framework, termed \emph{BBQ}, that obviates the need for auxiliary loss functions in binary quantization.
BBQ centers prequantized features channel-wise via batch normalization, encouraging more balanced sign frequencies.
When combined with a probability-theoretic gradient estimator, the proposed method outperforms existing baselines on a representative image-autoencoding benchmark.
\end{abstract}

\section{Introduction}
\label{sec:intro}

Representing continuous-valued data with compact symbolic features (\emph{quantization}) has been an important research objective in deep learning.
Quantization enables the generation of arbitrary data---including images \citep{Esser+21} and audio \citep{Polyak+21}---within the unified framework of language modeling; sequences of symbolic features can be generated effectively by autoregressive predictions, exploiting the flexibility of input embeddings and categorical output distributions \citep{vandenOord+16}.

A major challenge in quantization lies in its non-differentiability; for neural networks to be optimized by a gradient-based method, they must be composed of smooth functions, and the discreteness of quantization cuts off this chain.
Accordingly, researchers have engaged in developing pseudo-derivatives of quantization that function well within the joint optimization of networks \citep{Jang+17,vandenOord+17_VQVAE}.
Recent studies have found that simply rounding scalar values of each feature channel to fixed, predefined levels \citep[\emph{scalar quantization};][]{Mentzer+24} can achieve greater learning stability than quantizing entire feature vectors \citep[\emph{vector quantization};][]{vandenOord+17_VQVAE}.
Moreover, scalar quantization eliminates various complex ingredients necessary for learning vector quantization such as auxiliary losses.
Consequently, the entire network can be trained based on the task objective alone, just as with continuous-valued layers.

An extreme implementation of scalar quantization is the binary encoding of feature values by their sign ($\pm 1$).
Such binary quantization is appealing because of its simplicity and the interpretability of its symbolic representation;
each channel in binary quantization corresponds to a single bit,
whereas finer-grained quantization blurs the distinction between channel dimensions and quantization levels in the resulting codes.
However, prior research has shown that effective learning of binary quantization requires an auxiliary regularization loss, unlike finer-grained quantization \citep{Yu+24,Zhao+25}.
This extra requirement undermines one of the original advantages of scalar quantization mentioned above.

\begin{figure*}
	\centering
	\input{figs/concept.tex}
	\caption{Schematic illustration of prequantized features and their regularization.
	The scatter plot represents the joint distribution of two-dimensional toy distributions ($D=2$)
	and the kernel-density plot on each axis (channel) estimates the marginal distribution (with its median indicated by the dashed line).
	The quadrants split by the dashed lines correspond to the distinct tokens encoded by two-bit binary quantization.
	(Center, gray)
	without regularization, raw prequantized features may have a biased distribution, which reduces the representative power of binary encoding.
	(Left, blue)
	existing methods regularize this feature distribution by minimizing an auxiliary loss,
	which is satisfied when the features are evenly split along the directions of vectors in $\{\pm 1\}^D$ (see \textsection\ref{sec:aux} for details).
	(Right, orange)
	The proposed regularization (BBQ) instead batch-normalizes the prequantized features, centering each channel around zero.
	Note that BBQ is theoretically suboptimal---though not empirically inferior to the loss-based regularization---as individual channels are normalized independently and therefore can remain correlated with one another.
	See \textsection\ref{sec:limitations} for details on this limitation.}
	\label{fig:concept}
\end{figure*}
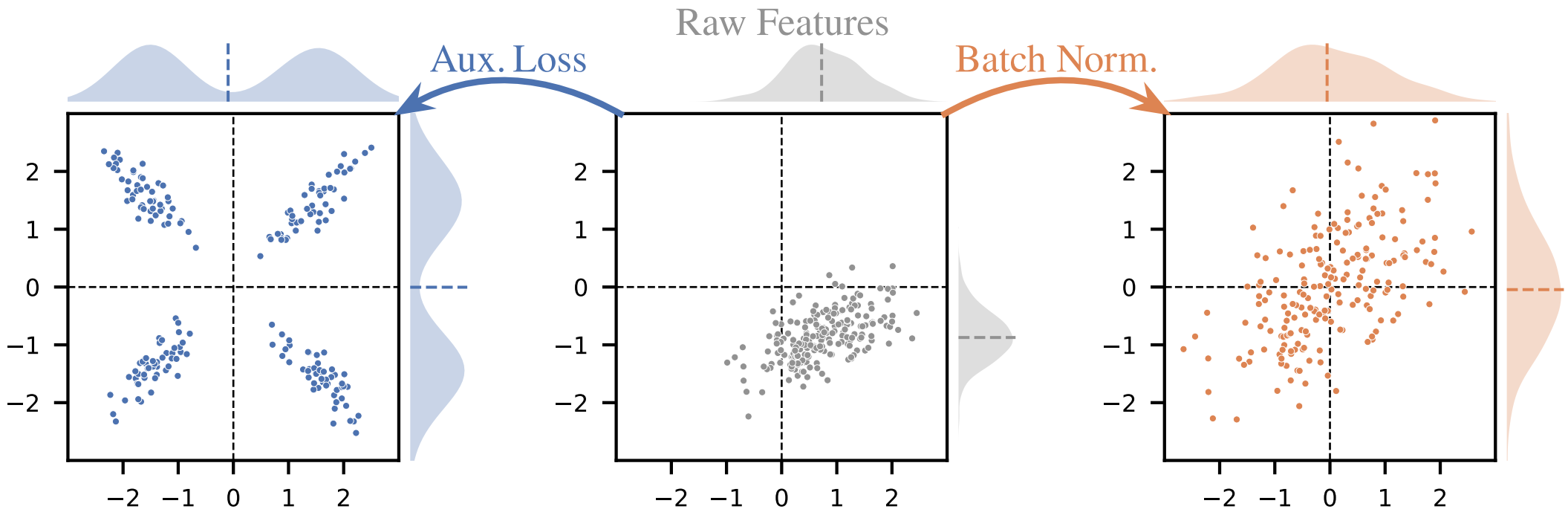

Specifically, the regularization loss is designed for balancing negative and positive values in the prequantized features
(the left panel in Fig.~\ref{fig:concept}; see \textsection\ref{sec:aux} for details).
Binary encoding achieves maximum entropy when its bits are independent and uniformly distributed, so imbalanced sign frequencies in any channel, as well as inter-channel dependencies, can reduce the representational capacity of the code.
Previous studies prevented this undesirable situation by directly penalizing the non-uniformity through a loss function.

This study explores a simple alternative approach to balancing the prequantized features---termed \emph{BBQ}---using \emph{batch normalization}.
Instead of pushing them toward specific locations via an auxiliary loss, BBQ centers (and scales) the prequantized feature values in each channel (the right panel in Fig.~\ref{fig:concept}).
Additionally, a novel derivative estimation at the quantization is proposed.
Combining these two ingredients, BBQ achieves \underRevision{better performance than the existing baseline methods.}

The remainder of this paper is organized as follows.
\textsection\ref{sec:review} establishes preliminaries on binary scalar quantization while reviewing related studies.
\textsection\ref{sec:methods} introduces the proposed method, and \textsection\ref{sec:experiments} assesses its empirical performance based on \underRevision{a standard benchmark.}
\textsection\ref{sec:discussions} discusses the theoretical and experimental results and concludes this study.

\section{Preliminaries \& Related Studies}
\label{sec:review}

\subsection{Discrete Autoencoding}
\label{sec:preliminaries_disc-ae}

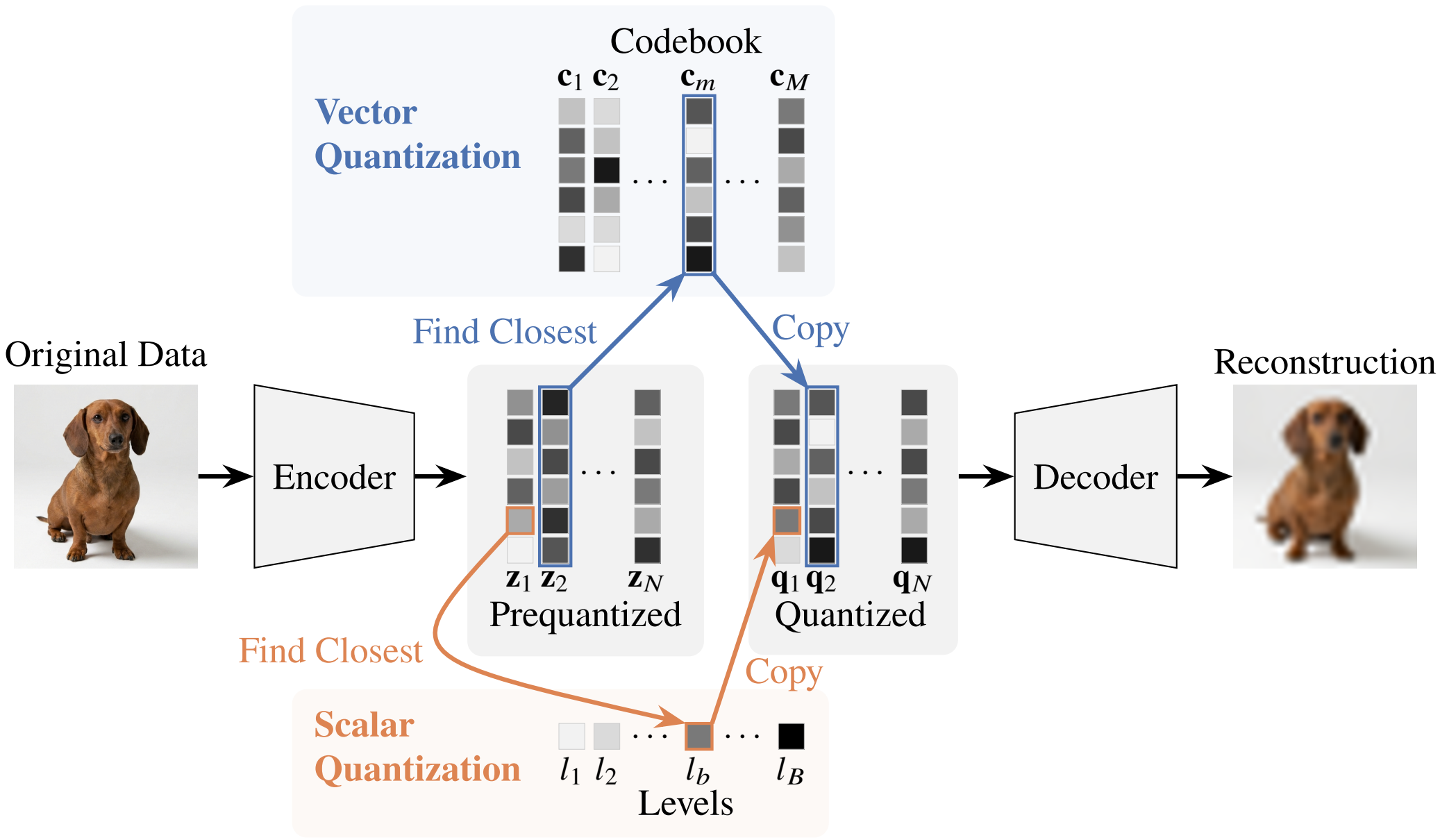
\begin{figure*}
	\centering
	\input{figs/discrete-ae.tex}
	\caption{Schematic illustration of discrete autoencoding with vector/scalar quantization.
	Original data are first compressed spatially into a sequence of continuous-valued feature vectors ($\mathbf{z}_{1},\dots,\mathbf{z}_{N} \in \mathbb{R}^D$) by an encoder network.
	These features are then vector-/scalar-quantized and converted back to the original data by a decoder network.
	(Blue) vector quantization approximates entire prequantized feature vectors ($\mathbf{z}_{n}$) by the closest codebook vector ($\mathbf{q}_n = \operatorname{argmin}_{\mathbf{c}_m} \| \mathbf{z}_n - \mathbf{c}_m \|_2$).
	(Orange) scalar quantization, on the other hand, rounds individual channels to predefined levels ($q_{n,d} = \operatorname{argmin}_{l_{b}} \lvert z_{n,d} - l_{b} \rvert$).}
	\label{fig:discrete-ae}
\end{figure*}

Vector and scalar quantization aim to obtain discrete latent representations of data, such as images and audio, that can be generated by an autoregressive language model.
This is typically implemented as a discrete autoencoding task (Fig.~\ref{fig:discrete-ae}).
The input data are first compressed spatially into a sequence of continuous-valued feature vectors, $\mathbf{z}_{1},\dots,\mathbf{z}_{N} \in \mathbb{R}^D$, by an encoder network.
Then, vector/scalar quantization maps them to discrete representations, $\mathbf{q}_{1},\dots,\mathbf{q}_{N} \in \mathbb{R}^D$, which take values from a finite set.
These discrete features are converted back to the original data by a decoder, and the entire network is trained to improve reconstruction quality, minimizing the simple mean-squared/absolute reconstruction error, a domain-specific perceptual loss, and/or an adversarial loss between the original data and the reconstruction \citep{Esser+21,Polyak+21}.
When combined with an additional language model on the discrete latents, the trained decoder can synthesize naturalistic data from the model-generated latents.

The distinction between vector and scalar quantization lies in how raw continuous-valued features are mapped to discrete representations: $\mathbf{z}_{n} = (z_{n,1},\dots, z_{n,D})^{\textsf{T}} \mapsto \mathbf{q}_{n} = (q_{n,1},\dots, q_{n,D})^{\textsf{T}}$.
On the one hand, vector quantization is equipped with a set of learnable reference vectors ($\mathbf{c}_1, \dots, \mathbf{c}_M \in \mathbb{R}^D$; commonly called a \emph{codebook}) and matches entire feature vectors to the nearest reference vector \citep{vandenOord+17_VQVAE,Fifty+25,Zhu+25}; i.e., $\mathbf{q}_n = \operatorname{argmin}_{\mathbf{c}_m} \| \mathbf{z}_n - \mathbf{c}_m \|_2$.

On the other hand, scalar quantization rounds individual channels of the feature vectors to predefined levels, $l_1, \dots, l_B$; i.e., $q_{n,d} = \operatorname{argmin}_{l_{b}} \lvert z_{n,d} - l_{b} \rvert$.
For binary quantization ($B=2$), each feature value $z_{n,d}$ is mapped to $l_1 = -1$ when $z_{n,d}<0$ and to $l_2 = +1$ when $z_{n,d} \geq 0$ \citep{Yu+24,Zhao+25}.
In finer-grained quantization, different channels can optionally have different numbers of levels \citep[finite scalar quantization, abbreviated as FSQ;][]{Mentzer+24}.

Unlike vector quantization, the quantized values in scalar quantization do not depend on learnable parameters (or codebook vectors).
Previous studies have empirically demonstrated that this property of scalar quantization effectively prevents the \emph{code collapse} problem of vector quantization, in which a majority of codebook vectors remain unmatched by any of the latent features \citep{Mentzer+24,Yu+24}.

\subsection{Binary Scalar Quantization}
\label{sec:preliminaries_bin-quant}

This section reviews binary scalar quantization \citep[][]{Yu+24,Zhao+25} and establishes a mathematical formalization upon which the proposed method is defined in \textsection\ref{sec:methods}.

Let $\mathbf{z}_n := (z_{n,1},\dots,z_{n,D})^{\textsf{T}} \in \mathbb{R}^D$ represent the $n$-th latent feature vector in a training mini-batch,
and $q_{n,d} \in \{ \pm 1\}$ the quantized value of $z_{n,d} \in \mathbb{R}$,
where individual input data and their internal spatial positions (e.g., individual images and their latent pixels) are jointly indexed by $n$.
The mapping from $z_{n,d}$ to $q_{n,d}$ is typically performed in the following two steps:
\begin{align}
	s_{n,d} &= \operatorname{Format}(z_{n,d})
	\label{eq:format}
	\\
	q_{n,d} &= \operatorname{sgn}(s_{n,d})
				+
				\underbracket{s_{n,d} - \mathtt{detach}(s_{n,d})}_{\text{Gradient Estimation}}
	\label{eq:ste}
\end{align}

Eq.~\ref{eq:format} transforms each raw feature value, $z_{n,d}$, into a form suitable for quantization, denoted by $s_{n,d}$.
For example, to avoid extremely large absolute values, one may bound the range of prequantized values to the interval $[-1,1]$ rather than allowing values over $\mathbb{R}$ \citep[e.g., by $s_{n,d} = \tanh(z_{n,d})$;][]{Mentzer+24}.
This preparation step is optional; some previous studies directly quantize the raw feature values, $z_{n,d}$, from the encoder \citep[i.e., $\operatorname{Format}(\cdot)$ is the identity function; adopted in the lookup-free quantization, abbreviated as LFQ;][]{Yu+24}.
Conversely, other studies have proposed more complex transformations involving interactions between multiple channels.
\citet{Zhao+25}, for example, applied the $L_2$ normalization to $\mathbf{z}_n$, so that the resulting $\mathbf{s}_n := (s_{n,1},\dots,s_{n,D})^{\textsf{T}}$ lies on the $(D-1)$-dimensional hypersphere (binary spherical quantization, abbreviated as BSQ).%
\footnote{
	\citet{Zhao+25} also scaled $q_{n,d}$ by multiplying $D^{-1/2}$ so that the quantized vectors have the same unit $L_2$ norm as $\mathbf{s}_n$.
}

Eq.~\ref{eq:ste} combines the sign-based binary quantization%
\footnote{
	The range of the sign function is limited to $\{\pm 1\}$ by defining $\operatorname{sgn}(0) := +1$.
}
with the straight-through gradient estimation \citep[$s_{n,d} - \mathtt{detach}(s_{n,d})$;][]{vandenOord+17_VQVAE,Mentzer+24}.
The $\mathtt{detach}(\cdot)$ function behaves just like the identity function in the forward computation of the neural network, but its arguments are treated as constants and ignored in the gradient computation.
Consequently, Eq.~\ref{eq:ste} equals $\operatorname{sgn}(s_{n,d})$ in the forward pass but its derivative with respect to $s_{n,d}$ is $d q_{n,d} / d s_{n,d} = d s_{n,d} / d s_{n,d} = 1$, allowing backpropagation of gradients through the otherwise non-differentiable operation, $\operatorname{sgn}(\cdot)$,
and thereby joint training of the entire network.

The present study contributes a new formatting method for Eq.~\ref{eq:format} intended to improve training stability.

\subsection{Regularization by Auxiliary Loss}
\label{sec:aux}

Although scalar quantization was originally presented as requiring no auxiliary loss for stable learning \citep{Mentzer+24}, existing binary quantization methods can be unstable without such a loss \citep[see \textsection\ref{sec:experiments} for empirical demonstration;][]{Yu+24,Zhao+25}.
A typical implementation of such an auxiliary loss is based on pseudo-probabilities $\boldsymbol{\pi}_n := (\pi_{n,1},\dots,\pi_{n,2^D})$ that assign the latent feature vector $\mathbf{s}_n$ to one of the $2^D$ possible hard-quantized vectors (in $\{\pm 1\}^D$):
\begin{equation}
	\mathcal{L}_{\text{reg}}
		:=
			\underbracket{
			N^{-1}
			\sum_{n=1}^{N}
			H(\boldsymbol{\pi}_n)
			}
			_{\text{Classification Entropy}}
			-
			\underbracket{
			H\left(
				N^{-1}
				\sum_{n=1}^{N}
				\boldsymbol{\pi}_n
			\right)
			}_{\text{Utilization Entropy}}
			\label{eq:entropy-loss}
\end{equation}
where $H(\cdot)$ denotes entropy.
The exact definition of $\boldsymbol{\pi}_n$ varies across previous studies
and is therefore not reviewed individually here;
\citet{Zhao+25} provide a comprehensive review.
One goal of this study is to eliminate auxiliary losses such as $\mathcal{L}_{\text{reg}}$ entirely; accordingly, $\boldsymbol{\pi}_n$ is \emph{not} used in the proposed method.

The second term in Eq.~\ref{eq:entropy-loss}---named ``utilization entropy''---is the entropy of the averaged classification probability, whose maximization promotes uniform utilization of all the possible quantized vectors.
However, this objective can also be achieved by ``ambiguous'' classifications, in which each individual probability vector, $\boldsymbol{\pi}_n$, is uniform.
Geometrically speaking, this situation occurs when the prequantized features are placed equally apart from the possible quantized vectors.
Such ambiguous classifications have traditionally been considered
undesirable for gradient estimation (Eq.~\ref{eq:ste}),
as they can result in a substantial mismatch between the quantized output in the forward pass ($=\operatorname{sgn}(s_{n,d})$) and the gradients computed based on the prequantized values ($=s_{n,d}$).

This is why $\mathcal{L}_{\text{reg}}$ includes another term named ``classification entropy'', which penalizes the deviation of prequantized features from the nearest hard-quantized vectors.
This term averages the entropies of the individual classification probabilities and is minimized when each $\boldsymbol{\pi}_n$ is close to a onehot vector (i.e., confident classifications).

The central idea of the present study is to replace utilization-entropy maximization with normalization of the feature distribution.
Once utilization-entropy maximization is removed, the classification-entropy term also becomes unnecessary.

Moreover, this study introduces a novel interpretation of the (formatted) prequantized features, $s_{n,d}$;
while previous studies treated them simply as a smoothed approximation of the hard sign---and therefore have tried to push them close to the sign---the present study interprets $s_{n,d}$ as the \emph{expected value} of the sign under hypothetical noise added to the feature value.
Accordingly, $s_{n,d}$ need not lie close to $\pm 1$, which gives another reason to abandon the minimization of the classification entropy.
\textsection\ref{sec:erf} develops this interpretation in detail.

\section{Methods}
\label{sec:methods}

This study proposes a method for constructing suitable prequantized features (Eq.~\ref{eq:format}) so that the gradient estimation (Eq.~\ref{eq:ste}) works effectively.
Specifically, the proposed formatting function is the composition of batch normalization, $\operatorname{BatchNorm}(\cdot)$ \citep{IoffeSzegedy15}, and an adaptive error function, $\operatorname{erf}_{\sigma}(\cdot)$.
\begin{equation}
	s_{n,d}
		=
			\operatorname{erf}_{\sigma}
			\circ
			\operatorname{BatchNorm}
			(z_{n,d})
			\label{eq:whole}
\end{equation}

The following subsections describe these two components.

\subsection{Batch Normalization}
\label{sec:batch-norm}

As noted in the Introduction, centering the distribution of prequantized features around zero can improve the representational capacity of binary coding.
This study pursues this desideratum via batch normalization \citep{IoffeSzegedy15}:%
\footnote{
Batch normalization is typically combined with the learnable affine transformation \citep{IoffeSzegedy15}.
For simplicity, the present study turned off this setting.
}

\begin{align}
	\tilde{z}_{n,d}
		&=
			\operatorname{BatchNorm}
			\left(
				z_{n,d}
				;
				\mu_d,\varsigma_d
			\right)
		:=
			\frac{
				z_{n,d} - \mu_d
			}{
				\varsigma_d
			}
			\label{eq:batch-norm}
			\\
	\mu_d
		&:=
			\begin{cases}
				\mathmakebox[11em][l]{
				N^{-1} \sum_{n=1}^{N} z_{n,d}}
				&
					\text{During Training}
					\\
				\mathmakebox[11em][l]{
				\text{EMA}
				}
				&
					\text{At Inference}
			\end{cases}
			\label{eq:mean}
			\\
	\varsigma_d^2
		&:=
			\begin{cases}
				\mathmakebox[11em][l]{
				N^{-1} \sum_{n=1}^{N}
				\left(
					z_{n,d} - \mu_d
				\right)^2
				}
				&
					\text{During Training}
					\\
				\mathmakebox[11em][l]{
				\text{EMA (Not Used\textsuperscript{\ref{ft:bn-variance}})}
				}
				&
					\text{At Inference}
			\end{cases}
			\label{eq:var}
\end{align}
During training, $\mu_d$ and $\varsigma_d^2$ are the sample mean and variance of the batch, and their exponential moving average (EMA) is recorded for inference.%
\footnote{
	The EMA of $\varsigma_d^2$ is unnecessary in principle because only the sign of $\tilde{z}_{n,d}$ is used for inference.
	However, batch normalization in PyTorch lacks an option to turn off the tracking of the variance alone (retaining that of the mean).
	The EMA of $\varsigma_d^2$ was therefore retained solely for ease of implementation.
	\label{ft:bn-variance}
}%
\footnote{
	The experiments in \textsection\ref{sec:experiments} set the momentum of EMA to 0.1, adopting the default setting of PyTorch.
}
\textsection\ref{sec:vs-other-norms} justifies
the specific choice of batch normalization over other normalization methods \citep[e.g., layer normalization;][]{Ba+16_layernorm}.

\subsection{Adaptive Error Function}
\label{sec:erf}

Given the batch-normalized features, $\tilde{z}_{n,d}$, the final prequantized feature, $s_{n,d}$, is derived in a probability-theoretic formulation.
%
Consider an additive Gaussian noise $\epsilon \sim \mathcal{N}(0, \sigma^2)$ around $\tilde{z}_{n,d}$ ($\sigma \in \mathbb{R}_{+}$).
The prequantized feature, $s_{n,d}$, is then defined by the expected sign of $\tilde{z}_{n,d}+\epsilon$:
\begin{equation}
	s_{n,d}
	=
	\mathbb{E}\left[
		\operatorname{sgn}(\tilde{z}_{n,d}+\epsilon)
	\right]
		=
			\operatorname{erf}
			\left(
				\frac{\tilde{z}_{n,d}}{\sigma \sqrt{2}}
			\right)
		=:
			\operatorname{erf}_{\sigma}
			\left(
				\tilde{z}_{n,d}
			\right)
		\in \left(-1,1\right)
			\label{eq:expect-sgn}
\end{equation}
whose detailed derivation is provided in Appendix~\ref{sec:expect-sgn-proof}.

Unlike batch normalization, $\operatorname{erf}_{\sigma}(\cdot)$ preserves the sign of $\tilde{z}_{n,d}$;
i.e., $\operatorname{sgn}(s_{n,d}) = \operatorname{sgn}(\tilde{z}_{n,d})$.
Thus, the proposed function has no effect on the forward computation of the network.
Instead, Eq.~\ref{eq:expect-sgn} provides a mathematically grounded gradient estimator for binary quantization;
in combination with Eq.~\ref{eq:ste},
it defines a pseudo-derivative of $\operatorname{sgn}(\cdot)$ by marginalizing over hypothetical noise added to $\tilde{z}_{n,d}$.%
\footnote{
	It should be noted that the hypothetical Gaussian noise $\epsilon$ is \emph{never} sampled or materialized during training or inference,
	as it is integrated out when taking the expectation,
	$\mathbb{E}\left[
		\operatorname{sgn}(\tilde{z}_{n,d}+\epsilon)
	\right]
	=
	\int_{-\infty}^{\infty}
	\operatorname{sgn}\left(
		\tilde{z}_{n,d}+\epsilon
	\right)
	\mathbb{P}\left(
		\epsilon
	\right)
	d\epsilon$.
}

\begin{figure*}
	\centering
	\includegraphics[width=\columnwidth]{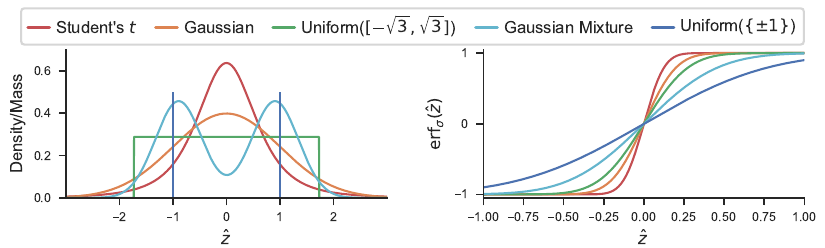}
	\caption{
		(Left)
		Probability density/mass functions of
		centered distributions with unit variance:
		(red) Student's $t$ distribution with degrees of freedom $\nu = 3$ and scaling by $1/\sqrt{3}$,
		(orange) standard Gaussian,
		(green) continuous uniform distribution over $[-\sqrt{3},\sqrt{3}]$,
		(cyan) mixture of two Gaussians with mean $\pm0.9$ and variance $1 - 0.9^2$,
		and
		(blue)
		binary uniform distribution over $\pm 1$.
		(Right)
		Error functions $\operatorname{erf}_\sigma(\cdot)$ with parameter $\sigma$ adapted to the distributions under $p_{\text{flip}}=0.05$.
		Monomodality decreases $\sigma$ as the probability density concentrates around the center, which in turn steepens $\operatorname{erf}_\sigma(\cdot)$ around zero.
		By contrast, bimodality increases $\sigma$, which is upper-bounded by the value adapted to the binary uniform distribution (see Appendix~\ref{sec:erf-sigma} for details).
		The adapted error function flattens as $\sigma$ grows.
	}
	\label{fig:erf}
\end{figure*}

$\operatorname{erf}_{\sigma}(\cdot)$ is parameterized by the standard deviation $\sigma>0$ of the Gaussian noise.
Rather than treating it as a fixed hyperparameter, BBQ dynamically adjusts $\sigma$ based on the empirical distribution in each training batch.%
\footnote{
	Note that $\operatorname{erf}_{\sigma}(\cdot)$ has no effect on the forward computation, so it can be skipped at inference. Accordingly, the optimization of $\sigma$ is only necessary during training.
}
Consider the probability that adding noise flips $\operatorname{sgn}(\tilde{z}_{n,d})$, which is given by the following equation (see \textsection\ref{sec:flip-proof} for its proof):
\begin{equation}
	\mathbb{P}\left(
		\operatorname{sgn}(\tilde{z}_{n,d}+\epsilon)
		\neq
		\operatorname{sgn}(\tilde{z}_{n,d})
	\right)
		=
			\Phi\left(
				-\frac{\lvert \tilde{z}_{n,d} \rvert}{\sigma}
			\right)
			\label{eq:flip}
\end{equation}
where $\Phi(\cdot)$ denotes the cumulative distribution function of the standard Gaussian.%
\footnote{
	$\Phi(\cdot)$ is implemented using
	the complementary error function, $\operatorname{erfc}(x) := 1 - \operatorname{erf}(x)$ ($\forall x \in \mathbb{R}$); i.e., $\Phi(x) = 2^{-1} \operatorname{erfc}(-x/\sqrt{2})$.
}
The value of $\sigma$ is then chosen so that the batch-averaged sign-flip probability matches a predefined target value, $p_{\mathrm{flip}} \in (0,1/2)$. In other words, $\sigma$ is the root of the following equation:
\begin{equation}
	\bar{p}(\sigma ; \tilde{z}_{1,d},\dots,\tilde{z}_{N,d})
	:=
	N^{-1}
	\sum_{n=1}^{N}
	\Phi\left(
		-\frac{\lvert \tilde{z}_{n,d} \rvert}{\sigma}
	\right)
		=
			p_{\mathrm{flip}}
			\label{eq:sigma}
\end{equation}
Eq.~\ref{eq:sigma} has a closed-form solution when $\tilde{z}_{n,d}$ also follows the standard Gaussian (and $N \to \infty$).%
\footnote{
	Strictly speaking, the closed-form solution requires only a centered Gaussian distribution;
	the unit variance is not necessary but automatically guaranteed after batch normalization.
	See Appendix~\ref{sec:erf-sigma} for the general result.
}
However, batch normalization does not guarantee that this assumption holds empirically.
Fig.~\ref{fig:erf} illustrates five different distributions having zero mean and unit variance,
along with the consequent variations of $\operatorname{erf}_{\sigma}(\cdot)$ adapted to them.
Accordingly, the equation is instead solved numerically by a safeguarded Newton method (see Appendix~\ref{sec:erf-sigma} for details).

\section{Experiments}
\label{sec:experiments}

To assess its empirical effectiveness, the proposed method, BBQ, was benchmarked on an image autoencoding task.
Scalar quantization methods---including FSQ \citep{Mentzer+24}, LFQ \citep{Yu+24}, and BSQ \citep{Zhao+25}---were compared in terms of reconstruction quality on ImageNet \citep{Deng+09}.
The architecture of encoder and decoder modules and the training objectives followed the VQGAN framework \cite[][]{Esser+21};
input images of size $256 \times 256$ were compressed into $16 \times 16$ feature maps by a convolutional neural network (CNN), and then reconstructed to their original size by another CNN after binary quantization of the latent channels.
These modules were jointly optimized to minimize the L1 and perceptual distances between the original and reconstructed images as well as an adversarial loss.
In addition, the baseline methods included the regularization loss (Eq.~\ref{eq:entropy-loss}) in their objectives, whereas BBQ did not use an auxiliary loss.
See Appendix~\ref{sec:vqgan_detail} for further details.

The channel size of the binary quantization was set to $D=16$, which corresponds to the vocabulary size of $2^D = 65536$.
Unlike binary quantization, FSQ allows different numbers of quantization levels across channels.
The experiment here used the six-channel configuration, $8 \times 8 \times 8 \times 5 \times 5 \times 5 = 64000$, recommended in the original study \citep{Mentzer+24} to approximately match the vocabulary size of binary quantization.

\begin{table*}
\centering
\caption{VQGAN reconstruction performance on the ImageNet validation set. Reported metrics are the uniformity of code usage in perplexity (PPL; upper-bounded by the vocabulary size) and reconstruction quality scores:
	Fr\'{e}chet Inception Distance (rFID),
	Inception Score (rIS),
	Learned Perceptual Image Patch Similarity (LPIPS; with the VGG backbone),
	Structural Similarity Index Measure (SSIM),
	and Peak Signal-to-Noise Ratio (PSNR).
	Best scores are highlighted in boldface and second best are underlined.}
\label{tab:vqgan}
{\fontsize{7.5}{8.5}\selectfont
\input{tables/vqgan.tex}
}
\end{table*}

Table~\ref{tab:vqgan} reports the benchmark scores.
BBQ outperformed the baseline models on three metrics of perceptual quality:
the reconstruction Fr\'{e}chet Inception Distance \citep[rFID;][]{Heusel+17},
reconstruction Inception Score \citep[rIS;][]{Salimans+16},
and
the Learned Perceptual Image Patch Similarity \citep[LPIPS;][]{Zhang+18_PerceptualLoss}.
It also achieved better
Structural Similarity Index Measure \citep[SSIM;][]{Wang+04}
and
Peak Signal-to-Noise Ratio (PSNR)%
---which evaluate the signal-level fidelity against the original images---
than the existing binary quantization methods (LFQ and BSQ),
although FSQ yielded even better scores on these metrics.

It is noteworthy that the greater uniformity of code usage did \emph{not} improve the reconstruction quality.%
\footnote{
	Note that no code remained unused in any of the evaluated methods (i.e., code collapse was not encountered). This is why code utilization was evaluated based on the perplexity of code frequencies, rather than the percentage of codes used at least once across the validation dataset \citep{Mentzer+24}.
}
The perplexity (PPL) of code frequencies was substantially lower for BBQ and FSQ than for LFQ and BSQ.
This suggests that the theoretical optimality of uniform coding---encouraged by the regularization loss (Eq.~\ref{eq:entropy-loss})---does not guarantee a more effective representation of empirical data.

\section{Discussions}
\label{sec:discussions}

\subsection{Summary of Findings}
\label{sec:summary}

This study proposed a new method, BBQ, for regularizing binary scalar quantization without relying on an auxiliary loss (e.g., Eq.~\ref{eq:entropy-loss}).
BBQ combines batch normalization of prequantized features (\textsection\ref{sec:batch-norm}) and a probabilistically motivated gradient estimator at quantization (\textsection\ref{sec:erf}).

Experiments with VQGAN-based autoencoding demonstrated the effectiveness of BBQ.
Its reconstruction quality was quantitatively superior to the existing binary quantization methods based on the auxiliary regularization loss.
Interestingly, BBQ yielded less uniform code usage than the baselines, which is suboptimal from an information-theoretic perspective.
The discrepancy between code uniformity and empirical representation quality warrants further theoretical investigation.

\subsection{Why ``Batch'' Normalization?}
\label{sec:vs-other-norms}

\begin{figure*}
	\centering
	\input{figs/norms.tex}
	\caption{Schematic illustration of normalization methods in deep learning.
	The methods differ in the axes over which sample means and variances are computed to normalize features; the relevant axes are highlighted in blue or red.
	The ``Batch'' axis indexes individual input data (e.g., images) and all but batch normalization compute separate means and variances for each input.
	The ``Position'' axis indexes latent pixels or tokens. The RNN/Transformer variant of layer normalization computes separate statistics at each position.
	The ``Channel'' axis indexes latent feature channels. Batch and instance normalization compute separate statistics for each channel (blue) whereas layer normalization combines channels when computing the statistics (red). Group normalization divides the channels into groups (of two in the figure) and computes statistics within each group.
	}
	\label{fig:norms}
\end{figure*}
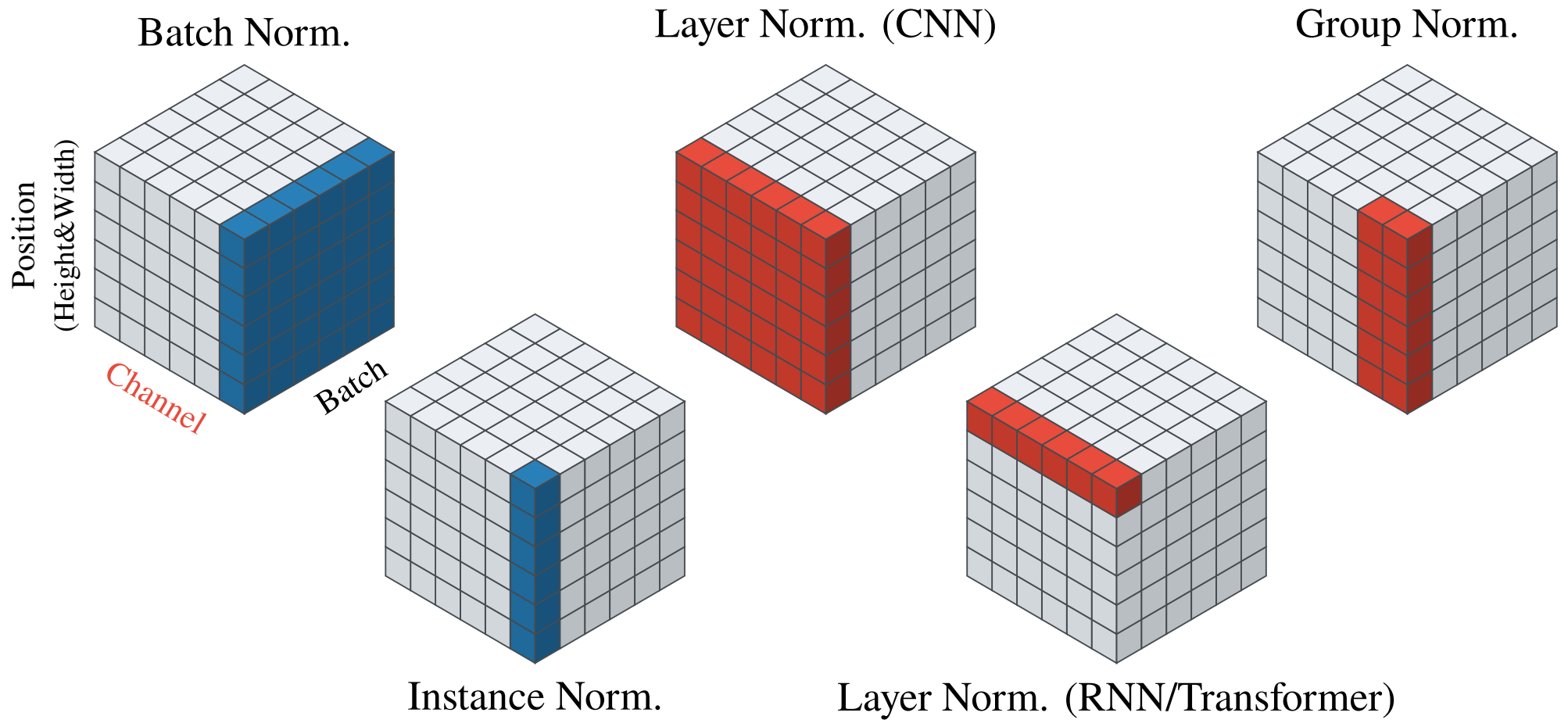

Modern deep learning uses several normalization techniques in addition to batch normalization \citep{IoffeSzegedy15}.
These methods differ in the axes over which the sample mean and variance are computed (Fig.~\ref{fig:norms});
for example, while batch normalization computes these statistics across inputs in a batch,
\emph{instance normalization} \citep[][]{Ulyanov+17} does so separately for each input.
On the one hand, this change allows independence from the global statistics estimated by moving averages of training data (Eq.~\ref{eq:mean}, \ref{eq:var}) and thereby alleviates the domain mismatch issue at inference.
On the other hand, it reduces the sample size available for the mean/variance estimation.
To compensate for this reduction, \emph{layer normalization} \citep{Ba+16_layernorm} aggregates feature values across all channels to increase the sample size for estimating the mean and variance.%
\footnote{
	Note that there exist two versions of layer normalization in the machine learning literature.
	The original study by \citet{Ba+16_layernorm} focused on recurrent neural networks (RNNs) and therefore feature values were normalized per time step, resulting in position-wise normalization (``Layer Norm.\ (RNN/Transformer)'' in Fig.~\ref{fig:norms}).
	Modern neural networks including Transformer \citep{Vaswani+17_AttentionIsAllYouNeed} and ConvNeXt \citep{Liu+22} also follow this definition.
	By contrast, \citet{WuHe18_groupnorm}, in their introduction of group normalization, formalized layer normalization as using the entire individual input (an image) to compute the sample mean and variance (``Layer Norm.\ (CNN)'').
}
\emph{Group normalization} \citep{WuHe18_groupnorm} takes a step back from this extreme approach and merges only a subset of channels for the mean/variance estimation.

Among these variants, centering across channels in layer and group normalizations (red-colored in Fig.~\ref{fig:norms}) is not guaranteed to yield the desired distribution of prequantized features.
In these settings, the zero-mean distribution can be achieved even when each channel has a biased average.
Such a biased distribution per channel causes suboptimal usage of available bits in binary quantization.

Moreover, scalar quantization typically uses a relatively small number of channels \citep[$D \leq 18$;][]{Yu+24}, because its growth exponentially expands the code vocabulary ($2^D$ for binary quantization).
This constrains the available sample size for layer and group normalizations.

Accordingly, batch normalization provides a more principled way to format prequantized features than these alternatives.
Note that the standard loss-based regularization (Eq.~\ref{eq:entropy-loss}) also includes entropy maximization of the batch-averaged classification probability vectors, so batch normalization is a natural counterpart to this approach.

\subsection{Theoretical Suboptimality}
\label{sec:limitations}

The empirical results show that BBQ does \emph{not} guarantee uniform utilization of its binary codes.
As illustrated in Fig.~\ref{fig:concept}, individual channels are normalized independently of one another, so correlations between channels can violate the independence assumption required for an optimal encoding.

A possible extension that enforces inter-channel decorrelation is to replace its batch normalization with zero-phase component analysis (ZCA) whitening \citep{BellSejnowski97,Krizhevsky09}.
Although it involves the eigendecomposition of the sample covariance matrix, whose time complexity is $O(\min \{ND^2, N^2D\})$, the channel dimensionality $D$ is typically set to a small value to keep the corresponding vocabulary size $2^D$ manageable by language models.
Accordingly, the computational cost is likely to scale linearly with the sample size $N$, which is the product of the batch and spatial dimensions.
This extension therefore deserves future investigation.

Additionally, mean-based centering in batch normalization does not guarantee equal frequencies of positive and negative features.
Instead, median-based centering is needed to ensure an exactly balanced split.
It remains an open question whether this theoretically desirable property improves BBQ's performance,
or whether the non-differentiability of the median---and the smoothing required to address it \citep{Cuturi+19,Blondel+20_sort,PrilloEisenschlos20}---might instead impair network training.


\section*{Acknowledgments}
\lccode`\0`\0
\lccode`\1`\1
\lccode`\2`\2
\lccode`\3`\3
\lccode`\4`\4
\lccode`\5`\5
\lccode`\6`\6
\lccode`\7`\7
\lccode`\8`\8
\lccode`\9`\9
\hyphenation{JP-24-H-0-0-7-7-4 JP-22-H-0-3-9-1-4 JP-24-K-1-5-0-8-7 JP-MJCR-25-U6 JP-MJCR-22-P5  JP-26-H-0-1-9-8-5 K35-XXVIII-620}
This study was supported by 
JSPS Grants-in-Aid for Scientific Research
A (JP24H00774, JP26H01985)
and C (JP24K15087);
and Kawai Foundation for Sound Technology \& Music.
Part of the computational work was carried out using the supercomputer system operated by the
Academic Center for Computing and Media Studies, Kyoto University.

\bibliographystyle{apalike-eprint}
\bibliography{takashi_references}

\appendix

\section{Details on the Adaptive Error Function}
\label{sec:erf-detail}

This section provides detailed derivations and solutions to Eq.~\ref{eq:expect-sgn}--\ref{eq:sigma}.

\subsection{Proof for Eq.~\ref{eq:expect-sgn}}
\label{sec:expect-sgn-proof}

\begin{lemma}\label{lem:prob-vs-cdf}
	Let $\epsilon \sim \mathcal{N}(0, \sigma^2)$ with $\forall \sigma > 0$.
	Then, for $\forall\tilde{z} \in \mathbb{R}$,
	\begin{equation*}
		\mathbb{P}\left(\operatorname{sgn}(\tilde{z} + \epsilon)=+1\right)
		=
		\Phi\left(\frac{\tilde{z}}{\sigma}\right)
	\end{equation*}
\end{lemma}
\begin{proof}
	By definition,
	$
		\mathbb{P}(\operatorname{sgn}(\tilde{z} + \epsilon)=+1)
		=
		\mathbb{P}(\tilde{z} + \epsilon \geq 0)
	$.
	Since $\epsilon/\sigma \sim \mathcal{N}(0,1)$,
	\begin{equation*}
		\mathbb{P}\left(\tilde{z} + \epsilon \geq 0\right)
		=
		\mathbb{P}\left(\frac{\epsilon}{\sigma} \geq -\frac{\tilde{z}}{\sigma}\right)
		=
		1-\mathbb{P}\left(\frac{\epsilon}{\sigma} < -\frac{\tilde{z}}{\sigma}\right)
		=
		1-\Phi\left(-\frac{\tilde{z}}{\sigma}\right)
		=
		\Phi\left(\frac{\tilde{z}}{\sigma}\right)
	\end{equation*}
\end{proof}

\begin{proposition}[Eq.~\ref{eq:expect-sgn}]
	Let $\epsilon \sim \mathcal{N}(0, \sigma^2)$ with $\forall \sigma > 0$.
	Then, for $\forall\tilde{z} \in \mathbb{R}$,
	\begin{equation*}
		\mathbb{E}\left[
			\operatorname{sgn}\left(
				\tilde{z} + \epsilon
			\right)
		\right]
		=
		\operatorname{erf}\left(
			\frac{\tilde{z}}{\sigma \sqrt{2}}
		\right)
		=
		\operatorname{erf}_{\sigma}\left(
			\tilde{z}
		\right)
	\end{equation*}
\end{proposition}
\begin{proof}
	By Lemma~\ref{lem:prob-vs-cdf},
	\begin{align}
		\mathbb{E}\left[
			\operatorname{sgn}\left(
				\tilde{z} + \epsilon
			\right)
		\right]
		&=
		(+1)\mathbb{P}(\operatorname{sgn}(\tilde{z} + \epsilon)=+1)
		+
		(-1)\mathbb{P}(\operatorname{sgn}(\tilde{z} + \epsilon)=-1)
		\nonumber
		\\
		&=
		\Phi\left(
			\frac{\tilde{z}}{\sigma}
		\right)
		-
		\left(
			1-\Phi\left(
			\frac{\tilde{z}}{\sigma}
			\right)
		\right)
		\nonumber
		\\
		&
		=
		2\Phi\left(
			\frac{\tilde{z}}{\sigma}
		\right)
		-1
		\label{eq:expect-sgn-detail}
	\end{align}
	Since $\Phi(x) = 2^{-1}\left(1+\operatorname{erf}(x/\sqrt{2})\right)$ for $\forall x \in \mathbb{R}$,
	the right-hand side of Eq.~\ref{eq:expect-sgn-detail} equals
	$\operatorname{erf}_{\sigma}\left(
			\tilde{z}
		\right)$.
\end{proof}

\subsection{Proof for Eq.~\ref{eq:flip}}
\label{sec:flip-proof}

\begin{proposition}[Eq.~\ref{eq:flip}]
	Let $\epsilon \sim \mathcal{N}(0, \sigma^2)$ with $\forall \sigma > 0$.
	Then, for $\forall\tilde{z} \in \mathbb{R}$,
	\begin{equation*}
		\mathbb{P}\left(
		\operatorname{sgn}(\tilde{z}+\epsilon)
		\neq
		\operatorname{sgn}(\tilde{z})
		\right)
		=
			\Phi\left(
				-\frac{\lvert \tilde{z} \rvert}{\sigma}
			\right)
	\end{equation*}
\end{proposition}

\begin{proof}
	The proof proceeds by cases.

	First, consider $\operatorname{sgn}(\tilde{z})=+1$ ($\Leftrightarrow \tilde{z} \geq 0$).
	Then,
	\begin{align*}
		\mathbb{P}\left(
		\operatorname{sgn}(\tilde{z}+\epsilon)
		\neq
		\operatorname{sgn}(\tilde{z})
		\right)
		=
		\mathbb{P}\left(
		\operatorname{sgn}(\tilde{z}+\epsilon)
		=
		-1
		\right)
		&=
		\mathbb{P}\left(
		\tilde{z}+\epsilon
		<
		0
		\right)
		\\
		&=
		\mathbb{P}\left(
		\frac{\epsilon}{\sigma}
		<
		-
		\frac{\tilde{z}}{\sigma}
		\right)
		\\
		&=
		\Phi\left(
			-
			\frac{\tilde{z}}{\sigma}
		\right)
		&
		\left(\because \frac{\epsilon}{\sigma} \sim \mathcal{N}(0,1)\right)
	\end{align*}

	Next, consider $\operatorname{sgn}(\tilde{z})=-1$ ($\Leftrightarrow \tilde{z} < 0$).
	Then, 
	\begin{align*}
		\mathbb{P}\left(
		\operatorname{sgn}(\tilde{z}+\epsilon)
		\neq
		\operatorname{sgn}(\tilde{z})
		\right)
		=
		\mathbb{P}\left(
		\operatorname{sgn}(\tilde{z}+\epsilon)
		=
		+1
		\right)
		=
		\mathbb{P}\left(
		\tilde{z}+\epsilon
		\geq
		0
		\right)
		&=
		\Phi\left(\frac{\tilde{z}}{\sigma}\right)
		&(\because \text{Lemma}~\ref{lem:prob-vs-cdf})
		\\
		&=
		\Phi\left(-\frac{\lvert\tilde{z}\rvert}{\sigma}\right)
	\end{align*}

\end{proof}

\subsection{Solutions to Eq.~\ref{eq:sigma}}
\label{sec:erf-sigma}

Eq.~\ref{eq:sigma} has a closed-form solution when $\tilde{z}_{n,d}$ also follows a centered Gaussian.
This section derives these special cases and then describes numerical root-finding for other distributions.

\begin{proposition}
	Let 
	$\epsilon \sim \mathcal{N}(0, \sigma^2)$
	and
	$\tilde{Z} \sim \mathcal{N}(0, \sigma'^2)$
	with $\forall \sigma,\sigma' > 0$.
	Then, 
	\begin{equation*}
		\mathbb{P}
		\left(
			\operatorname{sgn}\left(
				\tilde{Z} + \epsilon
			\right)
			\neq
			\operatorname{sgn}\left(
				\tilde{Z}
			\right)
		\right)
			=
				\frac{\arctan(\sigma/\sigma')}{\pi}
	\end{equation*}
	This suggests that $\sigma = \tan(\pi p_{\mathrm{flip}})$ is the root for Eq.~\ref{eq:sigma}
	as $\tilde{z}_{n,d}$ are normalized and have the unit variance ($\sigma'=1$).
\end{proposition}
\begin{proof}
	With $Y := \tilde{Z} + \epsilon$,
	$(\tilde{Z}, Y)^{\mathsf{T}}$ follows a centered bivariate Gaussian distribution with $\operatorname{Var}(Y) = \sigma'^2 + \sigma^2$, $\operatorname{Cov}(\tilde{Z}, Y) = \sigma'^2$.
	Thus, the correlation is $\rho = \sigma' / \sqrt{\sigma'^2 + \sigma^2}$.

	By Sheppard's formula,
	$\mathbb{P}(
		\operatorname{sgn}(\tilde{Z})
		\neq
		\operatorname{sgn}(Y)
	) = \arccos(\rho) / \pi$.
	Let $\theta := \arccos(\rho)$.
	Then, $\tan(\theta) = \sigma/\sigma'$
	as $\cos(\theta) = \rho = \sigma' / \sqrt{\sigma'^2 + \sigma^2}$ and $\sin(\theta) = \sqrt{1 - \cos^2(\theta)} = \sigma / \sqrt{\sigma'^2 + \sigma^2}$.
	Hence, $\arccos(\rho) = \theta = \arctan(\sigma/\sigma')$, which proves the proposition.
\end{proof}

Another analytical solution is available when $\tilde{z}_{n,d}$ is uniformly distributed over $\{\pm 1\}$.
This special case also yields an upper bound on $\sigma$ given that $\tilde{z}_{n,d}$ is normalized to have zero mean and unit variance.

\begin{proposition}
	Let 
	$\tilde{Z}$ be an arbitrary random variable with zero mean and unit variance,
	and $\sigma$ be the root of
	$
		\mathbb{E}\left[
			\Phi\left(
				- \lvert \tilde{Z} \rvert
				/
				\sigma
			\right)
		\right]
		=
		p_{\text{flip}}
	$
	with $p_{\text{flip}} \in (0,1/2)$.
	Then,
	\begin{equation*}
		\sigma \leq -\frac{1}{\Phi^{-1}\left(p_{\text{flip}}\right)}
	\end{equation*}
	The equality holds when
	$\tilde{Z} \sim \operatorname{Uniform}(\{\pm 1\})$.
\end{proposition}

\begin{proof}
	Since $\Phi(\cdot)$ is a convex function in $(-\infty,0]$, Jensen's inequality gives:
	\begin{align*}
		&
		p_{\text{flip}}
		=
		\mathbb{E}\left[
			\Phi\left(
				-\frac{\lvert \tilde{Z} \rvert
					}{\sigma}
			\right)
		\right]
		\geq
		\Phi\left(
			-\frac{
				\mathbb{E}\left[
				\lvert \tilde{Z} \rvert
				\right]
			}{\sigma}
		\right)
		\\
	\Leftrightarrow
	&
		\Phi^{-1}(p_{\text{flip}})
		\geq
		-\mathbb{E}\left[
					\lvert \tilde{Z} \rvert
					\right]
		/
		\sigma
		\quad
		(\because \Phi(\cdot) \text{ is strictly monotonically increasing})
	\end{align*}
	Note that $\Phi^{-1}(\cdot)$ is negative in $(0,1/2)$, so
	$
		\sigma
		\leq
		-\mathbb{E}\left[
					\lvert \tilde{Z} \rvert
					\right]
		/
		\Phi^{-1}(p_{\text{flip}})
	$.
	By the assumption of zero mean and unit variance,
	$
	\mathbb{E}\left[
				\lvert \tilde{Z} \rvert
				\right]^2
	\leq
	\mathbb{E}\left[
				\lvert \tilde{Z} \rvert^2
				\right]
	=
	1
	\Leftrightarrow
	\mathbb{E}\left[
				\lvert \tilde{Z} \rvert
				\right]
	\leq
	1$, whose equality holds
	when $\lvert \tilde{Z} \rvert =1$ almost surely.
	Combining these facts yields 
	$
	\sigma
	\leq
	-
	1
	/
	\Phi^{-1}(p_{\text{flip}})
	$.
\end{proof}

For cases where $\tilde{z}_{n,d} \nsim \mathcal{N}(0, \sigma'^2)$ (and also $\tilde{z}_{n,d} \nsim \operatorname{Uniform}(\{\pm 1\})$), an appropriate value on $\sigma$ is estimated by the safeguarded Newton method.
Algorithm~\ref{alg:newton} and \ref{alg:newton-hist} provide its pseudocode;
the first is a straightforward implementation intended to illustrate the main idea,
whereas the second is designed for practical multi-GPU training.
In particular, it avoids the expensive \texttt{all\_gather()} operation in PyTorch to gather all feature values, $\tilde{z}_{1,d}, \dots, \tilde{z}_{N,d}$.
Note that Eq.~\ref{eq:sigma} still has a unique root without the Gaussian assumption (Proposition~\ref{prop:uniqueness}).

\begin{algorithm}[t]
\caption{Safeguarded Newton solver for Eq.~\ref{eq:sigma}}\label{alg:newton}
\begin{algorithmic}[1]
\Require 
	Feature values $\tilde{z}_{1},\dots,\tilde{z}_{N}$ (of a single channel);
	target probability of sign-flip $p_{\mathrm{flip}}\in(0,1/2)$;
	search bounds $0<\sigma_{\min}<\sigma_{\max}$ that bracket the root;
	number of iterations $K$
\Ensure
	$\sigma$ s.t. $\bar{p}(\sigma;\tilde{z}_{1},\dots,\tilde{z}_{N})\approx p_{\mathrm{flip}}$
\State
	$\xi_{\mathrm{lo}}\gets\log\sigma_{\min}$,
	\quad
	$\xi_{\mathrm{hi}}\gets\log\sigma_{\max}$
\State
	$\xi\gets\log\tan(\pi p_{\mathrm{flip}})$ \Comment{Gaussian solution as starting point}
\For{$k=1,\dots,K$}
	\State $v_n \gets \lvert \tilde{z}_{n} \rvert e^{-\xi}$
			for $\forall n$
			\Comment{shorthand for $\lvert \tilde{z}_{n} \rvert/\sigma$}
	\State $r \gets N^{-1}\sum_n\Phi(-v_n)-p_{\mathrm{flip}}$ \Comment{residual}
	\State $r' \gets N^{-1}\sum_n\phi(v_n) v_n$ \Comment{$r'=dr/d\xi$; $\phi$ is the standard Gaussian PDF}
	\State $\xi_{\mathrm{new}}\gets\xi-r/r'$ \Comment{Newton step}
	\If{$r<0$} \Comment{root above current $\xi$}
		\State $\xi_{\mathrm{lo}}\gets\xi$
	\Else \Comment{root below current $\xi$}
		\State $\xi_{\mathrm{hi}}\gets\xi$
	\EndIf
	\If{$\xi_{\mathrm{lo}}\le\xi_{\mathrm{new}}\le\xi_{\mathrm{hi}}$} 
		\State $\xi\gets\xi_{\mathrm{new}}$
	\Else
		\State $\xi\gets\tfrac12(\xi_{\mathrm{lo}}+\xi_{\mathrm{hi}})$ \Comment{bisection fallback}
	\EndIf
\EndFor
\State \Return $\sigma=e^{\xi}$
\end{algorithmic}
\end{algorithm}

\begin{algorithm}[t]
\caption{Safeguarded Newton solver for Eq.~\ref{eq:sigma} on a histogram (suitable for multi-GPU training)}\label{alg:newton-hist}
\begin{algorithmic}[1]
\Require 
	Histogram of $\lvert\tilde{z}_{1}\rvert,\dots,\lvert\tilde{z}_{N}\rvert$ (for a single channel) with bin centers $m_1,\dots,m_B$ and corresponding relative frequencies $h_1,\dots,h_B$;
	target probability of sign-flip $p_{\mathrm{flip}}\in(0,1/2)$;
	search bounds $0<\sigma_{\min}<\sigma_{\max}$ that bracket the root;
	number of iterations $K$
\Ensure
	$\sigma$ s.t. $\bar{p}(\sigma;\tilde{z}_{1},\dots,\tilde{z}_{N})\approx p_{\mathrm{flip}}$
\State
	$\xi_{\mathrm{lo}}\gets\log\sigma_{\min}$,
	\quad
	$\xi_{\mathrm{hi}}\gets\log\sigma_{\max}$
\State
	$\xi\gets\log\tan(\pi p_{\mathrm{flip}})$ \Comment{Gaussian solution as starting point}
\For{$k=1,\dots,K$}
	\State $v_b \gets m_b e^{-\xi}$
			for $\forall b$
			\Comment{shorthand for $m_b/\sigma$}
	\State $r \gets \sum_bh_b\Phi(-v_b)-p_{\mathrm{flip}}$ \Comment{residual}
	\State $r' \gets \sum_bh_b\phi(v_b) v_b$ \Comment{$r'=dr/d\xi$; $\phi$ is the standard Gaussian PDF}
	\State $\xi_{\mathrm{new}}\gets\xi-r/r'$ \Comment{Newton step}
	\If{$r<0$} \Comment{root above current $\xi$}
		\State $\xi_{\mathrm{lo}}\gets\xi$
	\Else \Comment{root below current $\xi$}
		\State $\xi_{\mathrm{hi}}\gets\xi$
	\EndIf
	\If{$\xi_{\mathrm{lo}}\le\xi_{\mathrm{new}}\le\xi_{\mathrm{hi}}$}
		\State $\xi\gets\xi_{\mathrm{new}}$
	\Else
		\State $\xi\gets\tfrac12(\xi_{\mathrm{lo}}+\xi_{\mathrm{hi}})$ \Comment{bisection fallback}
	\EndIf
\EndFor
\State \Return $\sigma=e^{\xi}$
\end{algorithmic}
\end{algorithm}

\begin{proposition}
	\label{prop:uniqueness}
	Let $\tilde{z}_{1},\dots,\tilde{z}_{N} \in \mathbb{R}$ be arbitrary feature values (in an arbitrary channel),
	and $N_{0}$ be the number of zero-valued features (i.e., $N_{0} := \sum_{n=1}^{N} \mathds{1}[\tilde{z}_{n}=0]$). Also, assume that at least one feature is non-zero ($N_{0} < N$). Then, for an arbitrary target probability of sign-flip, $p_{\mathrm{flip}} \in (N_0/2N,1/2)$, the equation $\bar{p}(\sigma;\tilde{z}_{1},\dots,\tilde{z}_{N}) := N^{-1} \sum_{n=1}^{N} \Phi(-\lvert \tilde{z}_n \rvert / \sigma) =  p_{\mathrm{flip}}$ (Eq.~\ref{eq:sigma}) has a unique root.
\end{proposition}

\begin{proof}
	It suffices to prove that the function $\bar{p}(\cdot ;\tilde{z}_{1},\dots,\tilde{z}_{N})$ (1) is continuous, (2) is strictly monotonically increasing, and (3) has limits at both ends of $(0,\infty)$.
	The existence of the root follows from (1) and (3) by the intermediate value theorem, and (2) ensures its uniqueness.

	\vspace{0.5em}
	\noindent
	\underline{(1) \emph{Continuity}:}
	Observe that 
	$g_n(\sigma) := -\lvert \tilde{z}_n \rvert / \sigma$
	and $\Phi$ are both continuous
	for $\sigma > 0$.
	Their compositions $\Phi \circ g_n$ are therefore continuous as well,
	and so is their average $\bar{p}(\sigma;\tilde{z}_{1},\dots,\tilde{z}_{N}) = N^{-1} \sum_{n=1}^{N} \Phi \circ g_n(\sigma)$.

	\vspace{0.5em}
	\noindent
	\underline{(2) \emph{Strict Monotonicity}:}
	The derivative of each component is
	\begin{equation}
		\frac{d}{d \sigma}
			\Phi \circ g_n\left(\sigma\right)
			=
			\phi\left(-\frac{\lvert \tilde{z}_n \rvert}{\sigma}\right)
			\frac{\lvert \tilde{z}_n \rvert}{\sigma^2}
			\geq 0
			\quad
			(\because \forall x \in \mathbb{R}, \phi(x) > 0)
			\label{eq:der-term-der-sigma}
	\end{equation}
	where $\phi(\cdot)$ is the probability density function of the standard Gaussian.
	This derivative is zero if and only if $\tilde{z}_n=0$.
	By assumption, there exists at least one non-zero feature value, and therefore the average $\bar{p}(\sigma;\tilde{z}_{1},\dots,\tilde{z}_{N})$ is strictly increasing.

	\vspace{0.5em}
	\noindent
	\underline{(3) \emph{Limits}:}
	On the one hand, for each $n$ satisfying $\tilde{z}_n \neq 0$, $\lim_{\sigma \to 0} g_n(\sigma) = -\infty$ and $\lim_{x \to -\infty} \Phi(x) = 0$ yield $\lim_{\sigma \to 0} \Phi \circ g_n(\sigma) = 0$.
	The other components having $\tilde{z}_n = 0$ contribute $\Phi \circ g_n (\sigma) \equiv \Phi(0) = 1/2$ to the sum.
	Hence, $\lim_{\sigma \to 0} \bar{p}(\sigma;\tilde{z}_{1},\dots,\tilde{z}_{N}) = N_0 / 2N$.

	On the other hand, for all $n$, $\lim_{\sigma \to \infty} g_n(\sigma) = 0$, so $\lim_{\sigma \to \infty} \Phi \circ g_n(\sigma) = \Phi(0) = 1/2$.
	Their average is therefore $1/2$ as well.
\end{proof}

\begin{remark}
	In Proposition~\ref{prop:uniqueness}, the minimal value of the target sign-flip probability, $p_{\mathrm{flip}}$, is limited to $N_0/2N$, not $0$, where $N_0$ denotes the number of zero-valued features among $N$ samples.
	However, since $\tilde{z}_{n,d}$ are batch-normalized values, zero-valued features are those that exactly match the sample mean, and therefore unlikely to be encountered in practice.
\end{remark}

\subsection{Partial Derivatives of \texorpdfstring{$\boldsymbol{\sigma}$}{sigma}}

While Algorithm~\ref{alg:newton} and \ref{alg:newton-hist} do not support automatic differentiation, the partial derivative of $\sigma$ with respect to $\tilde{z}_{n,d}$ has a closed-form expression, provided that $\sigma$ is the \emph{exact} root of Eq.~\ref{eq:sigma}. This derivative can therefore be incorporated into backpropagation through the network.

\begin{proposition}
	\label{prop:derivative}
	Let $\sigma$ be the root of $\bar{p}(\sigma;\tilde{z}_{1},\dots,\tilde{z}_{N}) =  p_{\mathrm{flip}}$
	for arbitrary feature values satisfying $\tilde{z}_{n} \neq 0$ ($\forall n = 1,\dots,N$) and an arbitrary target probability of sign-flip $p_{\mathrm{flip}} \in (0,1/2)$.
	Then:
	\begin{equation*}
		\frac{\partial \sigma}{\partial \tilde{z}_{n}}
			= \frac{\sigma w_{n} \operatorname{sgn}(\tilde{z}_{n})
					}{\sum_{j=1}^{N} w_j \lvert \tilde{z}_{j} \rvert}
	\end{equation*}
	where $w_{n} := \exp(-\tilde{z}_{n}^2 / 2\sigma^2)$.
\end{proposition}

\begin{proof}
	Let $F(\sigma, \tilde{\mathbf{z}}) := \bar{p}(\sigma;\tilde{\mathbf{z}}) - p_{\mathrm{flip}}$
	where $\tilde{\mathbf{z}} := (\tilde{z}_{1},\dots,\tilde{z}_{N})$.
	Then, the root $\sigma(\tilde{\mathbf{z}})$ satisfies $F(\sigma(\tilde{\mathbf{z}}),\tilde{\mathbf{z}}) = 0$.
	By Eq.~\ref{eq:der-term-der-sigma}, $\partial F/ \partial \sigma > 0$ whenever at least one feature value is non-zero, and thus,
	the implicit function theorem yields:
	\begin{equation*}
		\frac{\partial \sigma}{\partial \tilde{z}_{n}}
		=
		\left.
		- \left(
			\frac{\partial F}{\partial \tilde{z}_{n}}
		\right)
		\middle/
		\left(
			\frac{\partial F}{\partial \sigma}
		\right)
		\right.
	\end{equation*}

	\noindent
	\underline{\emph{Numerator}:}
	Only the $n$-th term of $F$ depends on $\tilde{z}_{n}$ and:
	\begin{align*}
		&
		\frac{d}{d \tilde{z}_{n}}
		\Phi\left(- \frac{\lvert \tilde{z}_{n} \rvert}{\sigma}\right)
		=
		\phi
		\left(- \frac{\lvert \tilde{z}_{n} \rvert}{\sigma}\right)
		\left(- \frac{\operatorname{sgn}\left(\tilde{z}_{n} \right)}{\sigma}\right)
		=
		- \frac{\operatorname{sgn}\left(\tilde{z}_{n} \right)}{\sigma}
		\phi
		\left(\frac{\lvert \tilde{z}_{n} \rvert}{\sigma}\right)
		\quad
		(\because
		\phi \text{ is symmetric})
	\\
	\Rightarrow
	&
	\frac{\partial F}{\partial \tilde{z}_{n}}
	=
	- N^{-1}
	\frac{\operatorname{sgn}\left(\tilde{z}_{n} \right)}{\sigma}
	\phi
	\left(\frac{\lvert \tilde{z}_{n} \rvert}{\sigma}\right)
	\end{align*}

	\noindent
	\underline{\emph{Denominator}:}
	Eq.~\ref{eq:der-term-der-sigma} in 
	the proof for Proposition~\ref{prop:uniqueness} gives:
	\begin{equation*}
		\frac{\partial F}{\partial \sigma}
			=
			N^{-1}
			\sum_{j=1}^{N}
			\phi\left(\frac{\lvert \tilde{z}_j \rvert}{\sigma}\right)
			\frac{\lvert \tilde{z}_j \rvert}{\sigma^2}
	\end{equation*}

	Thus,
	\begin{equation*}
		\frac{\partial \sigma}{\partial \tilde{z}_{n}}
		=
		\frac{
		\sigma
		\operatorname{sgn}\left(\tilde{z}_{n} \right)
		\phi
		\left(\frac{\lvert \tilde{z}_{n} \rvert}{\sigma}\right)
		}{
		\sum_{j=1}^{N}
		\phi\left(\frac{\lvert \tilde{z}_j \rvert}{\sigma}\right)
		\lvert \tilde{z}_j \rvert
		}
		=
		\frac{
		\sigma
		\operatorname{sgn}\left(\tilde{z}_{n} \right)
		(2\pi)^{-1/2}
		\exp(-\tilde{z}_{n}^2 / 2\sigma^2)
		}{
		\sum_{j=1}^{N}
		(2\pi)^{-1/2}
		\exp(-\tilde{z}_{j}^2 / 2\sigma^2)
		\lvert \tilde{z}_j \rvert
		}
		=
		\frac{\sigma w_{n} \operatorname{sgn}(\tilde{z}_{n})
					}{\sum_{j=1}^{N} w_j \lvert \tilde{z}_{j} \rvert}
	\end{equation*}
\end{proof}

To incorporate this derivative into PyTorch's automatic differentiation,
$\sigma$ is replaced by $\sigma_{\mathrm{grad}}$ as follows:
\begin{align*}
	\sigma_{\mathrm{grad}}
		&:=
			\sigma_{\mathrm{const}}
			+
			\sum_{n=1}^{N}
			\left(
			\frac{\partial \sigma}{\partial \tilde{z}_{n}}
			\right)
			\left(
				\tilde{z}_{n}
				-
				\mathtt{detach}\left(
					\tilde{z}_{n}
				\right)
			\right)
\end{align*}
where $\sigma_{\mathrm{const}}$ is the output of Algorithm~\ref{alg:newton} or \ref{alg:newton-hist}, which is treated as a constant during automatic differentiation (i.e., $\partial \sigma_{\mathrm{const}} / \partial \tilde{z}_{n} = 0$).
In the forward pass, each term in the sum equals zero and thus $\sigma_{\mathrm{grad}}=\sigma_{\mathrm{const}}$.
In the backward pass,
$\partial \sigma_{\mathrm{grad}} / \partial \tilde{z}_{n} = \partial \sigma / \partial \tilde{z}_{n}$, so the resulting gradient matches the implicit derivative.









\section{VQGAN}
\label{sec:vqgan_detail}

This section provides implementation details for the autoencoding experiment described in \textsection\ref{sec:methods}.

\subsection{Network Architecture}
\label{sec:vqgan_net}

The network architecture followed previous VQGAN studies on ImageNet \citep{Esser+21,Fifty+25}.
Input images were randomly cropped to $256 \times 256$ pixels during training,
and center-cropped to the same size at inference.
The encoder first expanded the channel dimensionality of the input images from 3 to 256 by convolution,
and then each of its layers doubled the channel size and halved the height and width (Table~\ref{tab:param_vqgan}).
The decoder performed the inverse operations (i.e., each layer upsampled the spatial size and decreased the channel size) and ultimately reconstructed the input images.
All convolutional kernels were $3 \times 3$.

Following previous studies on binary scalar quantization \citep{Yu+24,Zhao+25},
training employed the AdamW optimizer with $(\beta_1,\beta_2)=(0.9,0.99)$ and
a weight-decay coefficient of $10^{-4}$.
The learning rate was linearly warmed up from $0.0$ to \underRevision{$10^{-5}$}, and subsequently annealed to \underRevision{$10^{-6}$} using a cosine schedule.

\begin{table*}
	\centering
	\caption{Hyperparameters for VQGAN.}
	\label{tab:param_vqgan}
	\begin{tabular}{llc@{$\to$}c@{$\to$}c@{$\to$}c@{$\to$}c@{$\to$}c}
	\toprule
	\multirow{2}{*}{Latent Channels}&
	Encoder&
		$128$&
			$128$&
				$256$&
					$256$&
						$512$&
							$2^D$
							\\
	&
	Decoder&
		$2^D$&
			$512$&
				$256$&
					$256$&
						$128$&
							$128$
							\\
	\midrule
	\multirow{2}{*}{Height \& Width}&
	Encoder&
		$256$&
			$128$&
				$64$&
					$32$&
						$16$&
							$16$
							\\
	&
	Decoder&
		$16$&
			$16$&
				$32$&
					$64$&
						$128$&
							$256$\\
	\midrule
	\multicolumn{2}{l}{Batch Size}&
		\multicolumn{3}{r}{32}\\
	\multicolumn{2}{l}{Training Epochs}&
		\multicolumn{3}{r}{20}\\
	\multicolumn{2}{l}{Warmup Iterations}&
		\multicolumn{3}{r}{40,000}\\
	\bottomrule
	\end{tabular}
\end{table*}

\subsection{Learning Objective}
\label{sec:vqgan_loss}

The models were trained using the following objective:

\begin{equation}
	\mathcal{L}_{\text{VQGAN}}
		=
			\underbracket{
				| x - \mathcal{M}(x) |_1
			}_{L1}
			+
			\lambda_{\text{Per}}
			\overbracket{
			\sum_{l} \| \mathcal{P}_l(x) - \mathcal{P}_l\circ \mathcal{M}(x) \|_2^2
			}^{\text{Perceptual}}
			\underbracket{
			-
			\lambda_{\text{GAN}}
			\mathcal{G} \circ \mathcal{M}(x)
			}_{\text{Adversarial}}
\end{equation}
$\mathcal{M}$ denotes the model network reconstructing original images $x$ through discrete latent representations.
$\mathcal{P}_l$ is a perceptual-loss function implemented by the VGG-16 layers pretrained on image classification and finetuned to predict image-similarity judgments by human evaluators \citep{Johnson+16,Zhang+18_PerceptualLoss}.
$\mathcal{G}$ is an adversarial discriminator network \citep[PatchGAN implementation;][]{Isola+17}, which was trained with the hinge loss:

\begin{equation*}
	\mathcal{L}_{\text{disc}}
		:=
			\max\{0, 1 - \mathcal{G}(x)\}
			+
			\max\{0, 1 + \mathcal{G}\circ\mathcal{M}(x)\}
			\label{eq:hinge}
\end{equation*}
The weights $\lambda_{\text{Per}}$ and $\lambda_{\text{GAN}}$ were both set to 0.1 following previous studies \citep{Yu+24,Zhao+25}.

\end{document}

%% file: figs/concept.tex
\newlength{\interPanel}
\setlength{\interPanel}{0.25in}
\newlength{\panelWidth}
\setlength{\panelWidth}{(\columnwidth-2\interPanel)/3}
\newlength{\KDEoffset}
\setlength{\KDEoffset}{\panelWidth/6}
\begin{tikzpicture}[inner sep=0pt]

\node[anchor=center] (raw) at (0,0){
	\includegraphics[width=\panelWidth]{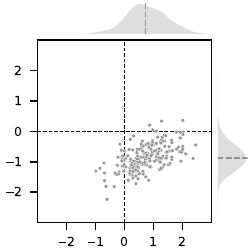}
};

\node [left=\interPanel of raw.west, anchor=east] (sphere) {
	\includegraphics[width=\panelWidth]{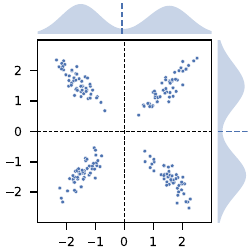}
};

\node [right=\interPanel of raw.east, anchor=west] (bn) {
	\includegraphics[width=\panelWidth]{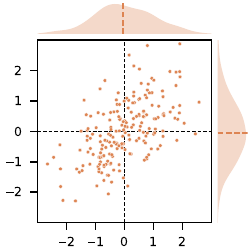}
};

\node [anchor=south, above=0em of raw.north, text=gray]
	(raw_label) {Raw Features};

\draw [-{Stealth}, ultra thick, blue]
	($(raw.north west) + (\KDEoffset,-\KDEoffset)$)
		to[bend right]
		node[above, outer sep=0.25em] {Aux.\,Loss}
		($(sphere.north east) + (-\KDEoffset,-\KDEoffset)$);

\draw [-{Stealth}, ultra thick, orange]
	($(raw.north east) + (-\KDEoffset,-\KDEoffset)$)
		to[bend left]
		node[above, outer sep=0.25em] {Batch Norm.}
		($(bn.north west) + (\KDEoffset,-\KDEoffset)$);
\end{tikzpicture}

%% file: figs/discrete-ae.tex
\begin{tikzpicture}[
	node distance=1.5em,inner sep=0pt,
	trapezium left angle=85,
	trapezium right angle=85,
	]
\definecolor{myGray}{gray}{0.95}

\node (input_img) at (0,0) {\includegraphics[width=0.125\columnwidth]{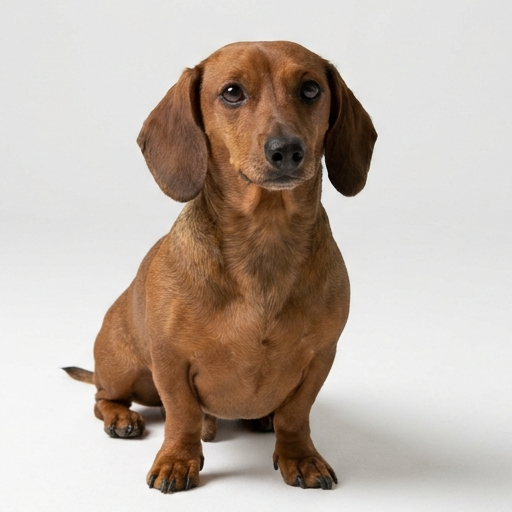}};
\node[above=0.25em of input_img.north,anchor=south] (input_ann) {Original Data};

\node[
	right=of input_img.east,
	anchor=west,
	draw,
	fill=myGray,
	trapezium,
	shape border rotate=270,
	minimum width=0.125\columnwidth, 
	trapezium stretches=true,
	inner sep=0.5em] (encoder) {Encoder};

\def\cbunit{1em}       
\def\cbsize{0.7}
\def\cbgapX{0.25}
\def\cbgapY{0.1}
\def\cbbaseX{0.0}
\def\cbbaseY{0.0}
\def\cblabelGap{2}
\def\cbcdotsPad{0.3}
\def\cbrows{6}
\def\highlightPad{0.75pt}

\begin{scope}[x=\cbunit, y=\cbunit, shift={($(encoder.east)+(2.5,0)$)}, local bounding box=prequant]

	\pgfmathsetmacro{\cbpitchX}{\cbsize + \cbgapX}
	\pgfmathsetmacro{\cbpitchY}{\cbsize + \cbgapY}

	\pgfmathsetmacro{\cbtotalH}{\cbrows * \cbsize + (\cbrows - 1) * \cbgapY}
	\pgfmathsetmacro{\cbbottomY}{\cbbaseY - \cbtotalH * 0.5}

	\pgfmathsetmacro{\cbinitX}{\cbbaseX}
	\xdef\cbcurX{\cbinitX}
	\def\cbcdotskey{cdots}

	\foreach \cbvals [count=\cbxi from 0] in {%
		{0, 30, 60, 20, 70, 40},%
		{65, 80, 35, 70, 40, 85},%
		cdots,%
		{80, 30, 50, 70, 20, 60}%
	} {
		\ifx\cbvals\cbcdotskey
		\pgfmathsetmacro{\cbcolCenterX}{\cbcurX + \cbcdotsPad + \cbsize * 0.5}
		\node[font=\small] at (\cbcolCenterX, \cbbaseY) {$\cdots$};

		\pgfmathsetmacro{\cbnextX}{\cbcurX + \cbpitchX + 2 * \cbcdotsPad}
		\xdef\cbcurX{\cbnextX}
		\else
		\pgfmathtruncatemacro{\cblabelNum}{\cbxi + 1}

		\foreach \cby [count=\cbyi from 0] in \cbvals {
			\pgfmathsetmacro{\cbgray}{5 + \cby * 0.95}
			\pgfmathsetmacro{\cellY}{\cbbottomY + \cbyi * \cbpitchY}

			\fill[black!\cbgray]
			(\cbcurX, \cellY)
			rectangle ++(\cbsize, \cbsize);
			\draw[black!20, ultra thin]
			(\cbcurX, \cellY)
			rectangle ++(\cbsize, \cbsize);

			\ifnum\cbxi=0
			\ifnum\cbyi=1
				\xdef\zOneTwoLeftX{\cbcurX}
				\pgfmathsetmacro{\tmpRightX}{\cbcurX + \cbsize}
				\xdef\zOneTwoRightX{\tmpRightX}
				\xdef\zOneTwoBottomY{\cellY}
				\pgfmathsetmacro{\tmpTopY}{\cellY + \cbsize}
				\xdef\zOneTwoTopY{\tmpTopY}
			\fi
			\fi
		}

		\ifnum\cbxi=1
			\xdef\zTwoLeftX{\cbcurX}
			\pgfmathsetmacro{\tmpRightX}{\cbcurX + \cbsize}
			\xdef\zTwoRightX{\tmpRightX}
			\xdef\zTwoBottomY{\cbbottomY}
			\pgfmathsetmacro{\tmpTopY}{\cbbottomY + \cbtotalH}
			\xdef\zTwoTopY{\tmpTopY}
		\fi

		\pgfmathsetmacro{\cbcolCenterX}{\cbcurX + \cbsize * 0.5}

		\node[
			anchor=north,
			yshift=-\cblabelGap,
			font=\small,
		] at (\cbcolCenterX, \cbbottomY) {%
			\ifnum\cbxi<2 $\mathbf{z}_{\cblabelNum}$\else $\mathbf{z}_{N}$\fi%
		};

		\pgfmathsetmacro{\cbnextX}{\cbcurX + \cbpitchX}
		\xdef\cbcurX{\cbnextX}
		\fi
	}

	\coordinate (z_1_2_sw) at (\zOneTwoLeftX, \zOneTwoBottomY);
	\coordinate (z_1_2_ne) at (\zOneTwoRightX, \zOneTwoTopY);

	\coordinate (z_2_1_sw) at (\zTwoLeftX, \zTwoBottomY);
	\coordinate (z_2_6_ne) at (\zTwoRightX, \zTwoTopY);

	\draw[thick, color=orange] (z_1_2_sw) rectangle (z_1_2_ne);

	\draw[thick, color=blue] ($(z_2_1_sw)+(-\highlightPad,-\highlightPad)$) rectangle ($(z_2_6_ne)+(\highlightPad,\highlightPad)$);

	\node [anchor=north west, yshift=-1em, xshift=-0.5em] at (0.0,\cbbottomY) {Prequantized};
\end{scope}

\begin{scope}[on background layer]
	\node[
	fit=(prequant),        
	fill=myGray,
	rounded corners=4pt,   
	inner sep=6pt          
	] (prequant_bg) {};
\end{scope}

\begin{scope}[x=\cbunit, y=\cbunit, shift={($(prequant_bg.north west)+(2.5, 2.5)$)}, local bounding box=codebook]

	\pgfmathsetmacro{\cbpitchX}{\cbsize + \cbgapX}
	\pgfmathsetmacro{\cbpitchY}{\cbsize + \cbgapY}

	\pgfmathsetmacro{\cbtotalH}{\cbrows * \cbsize + (\cbrows - 1) * \cbgapY}
	\pgfmathsetmacro{\cbbottomY}{0.0}
	\pgfmathsetmacro{\cbtopY}{\cbbottomY + \cbtotalH}
	\pgfmathsetmacro{\cbmidY}{\cbbottomY + \cbtotalH * 0.5}

	\pgfmathsetmacro{\cbinitX}{\cbbaseX}
	\xdef\cbcurX{\cbinitX}
	\def\cbcdotskey{cdots}

	\foreach \cbvals [count=\cbxi from 0] in {%
		{80, 10, 70, 50, 60, 20},
		{0, 10, 30, 90, 20, 10},
		cdots,
		{90, 70, 20, 60, 0, 65},
		cdots,
		{20, 40, 60, 30, 70, 50}
	} {
		\ifx\cbvals\cbcdotskey
			\pgfmathsetmacro{\cbcolCenterX}{\cbcurX + \cbcdotsPad + \cbsize * 0.5}
			\node[font=\small] at (\cbcolCenterX, \cbmidY) {$\cdots$};

			\pgfmathsetmacro{\cbnextX}{\cbcurX + \cbpitchX + 2 * \cbcdotsPad}
			\xdef\cbcurX{\cbnextX}
		\else
			\pgfmathtruncatemacro{\cblabelNum}{\cbxi + 1}

			\foreach \cby [count=\cbyi from 0] in \cbvals {
				\pgfmathsetmacro{\cbgray}{5 + \cby * 0.95}
				\pgfmathsetmacro{\cellY}{\cbbottomY + \cbyi * \cbpitchY}

				\fill[black!\cbgray]
					(\cbcurX, \cellY)
					rectangle ++(\cbsize, \cbsize);
				\draw[black!20, ultra thin]
					(\cbcurX, \cellY)
					rectangle ++(\cbsize, \cbsize);
			}

			\ifnum\cbxi=3
				\xdef\cMidLeftX{\cbcurX}
				\pgfmathsetmacro{\tmpRightX}{\cbcurX + \cbsize}
				\xdef\cMidRightX{\tmpRightX}
				\xdef\cMidBottomY{\cbbottomY}
				\xdef\cMidTopY{\cbtopY}
			\fi

			\pgfmathsetmacro{\cbcolCenterX}{\cbcurX + \cbsize * 0.5}

			\node[
				anchor=south,
				yshift=\cblabelGap,
				font=\small,
			] at (\cbcolCenterX, \cbtopY) {%
				\ifnum\cbxi<2
					$\mathbf{c}_{\cblabelNum}$%
				\else
					\ifnum\cbxi=3
						$\mathbf{c}_{m}$%
					\else
						$\mathbf{c}_{M}$%
					\fi
				\fi
			};

			\pgfmathsetmacro{\cbnextX}{\cbcurX + \cbpitchX}
			\xdef\cbcurX{\cbnextX}
		\fi
	}

	\coordinate (c_m_1_sw) at (\cMidLeftX, \cMidBottomY);
	\coordinate (c_m_1_se) at (\cMidLeftX+\cbsize, \cMidBottomY);
	\coordinate (c_m_6_ne) at (\cMidRightX, \cMidTopY);
	\draw[thick, color=blue] ($(c_m_1_sw)+(-\highlightPad,-\highlightPad)$) rectangle ($(c_m_6_ne)+(\highlightPad,\highlightPad)$);

	\node [anchor=south, yshift=1.2em, xshift=-0.0em] (codebook_title) at (\cMidLeftX, \cbtopY) {Codebook};
	\node [xshift=-1.em,anchor=north east,text=blue, align=left] at (0.0,\cMidTopY) {\textbf{Vector}\\\textbf{Quantization}};
\end{scope}

\begin{scope}[on background layer]
	\node[
		fit=(codebook),        
		fill=blue!5,
		rounded corners=4pt,   
		inner sep=6pt          
	] (codebook_bg) {};
\end{scope}


\begin{scope}[x=\cbunit, y=\cbunit, shift={($(prequant_bg.south west)+(2.5, -2.5)$)}, local bounding box=scalar]

	\pgfmathsetmacro{\cbpitchX}{\cbsize + \cbgapX}

	\pgfmathsetmacro{\cbinitX}{\cbbaseX}
	\xdef\cbcurX{\cbinitX}
	\def\cbcdotskey{cdots}

	\foreach \cbval [count=\cbxi from 0] in {%
		0,
		10,
		cdots,
		50,
		cdots,
		100
	} {
		\ifx\cbval\cbcdotskey
		\pgfmathsetmacro{\cbcolCenterX}{\cbcurX + \cbcdotsPad + \cbsize * 0.5}
		\pgfmathsetmacro{\cbcolCenterY}{\cbbaseY + \cbsize * 0.5}
		\node[font=\small, anchor=mid] at (\cbcolCenterX, \cbcolCenterY) {$\cdots$};

		\pgfmathsetmacro{\cbnextX}{\cbcurX + \cbpitchX + 2 * \cbcdotsPad}
		\xdef\cbcurX{\cbnextX}
		\else
		\pgfmathtruncatemacro{\cblabelNum}{\cbxi + 1}
		\pgfmathsetmacro{\cbgray}{5 + \cbval * 0.95}

		\fill[black!\cbgray]
			(\cbcurX, \cbbaseY)
			rectangle ++(\cbsize, \cbsize);
		\draw[black!20, ultra thin]
			(\cbcurX, \cbbaseY)
			rectangle ++(\cbsize, \cbsize);

		\ifnum\cbxi=3
			\xdef\bCellLeftX{\cbcurX}
			\pgfmathsetmacro{\tmpRightX}{\cbcurX + \cbsize}
			\xdef\bCellRightX{\tmpRightX}
			\xdef\bCellBottomY{\cbbaseY}
			\pgfmathsetmacro{\tmpTopY}{\cbbaseY + \cbsize}
			\xdef\bCellTopY{\tmpTopY}
		\fi

		\pgfmathsetmacro{\cbcolCenterX}{\cbcurX + \cbsize * 0.5}

		\node[
			anchor=north,
			yshift=-\cblabelGap,
			font=\small,
		] at (\cbcolCenterX, \cbbaseY) {%
			\ifnum\cbxi<2
			$l_{\cblabelNum}$%
			\else
			\ifnum\cbxi=3
				$l_{b}$%
			\else
				$l_{B}$%
			\fi
			\fi
		};

		\pgfmathsetmacro{\cbnextX}{\cbcurX + \cbpitchX}
		\xdef\cbcurX{\cbnextX}
		\fi
	}

	\coordinate (b_cell_nw) at (\bCellLeftX, \bCellTopY);
	\coordinate (b_cell_ne) at (\bCellRightX, \bCellTopY);

	\draw[thick, color=orange] (\bCellLeftX, \bCellBottomY) rectangle (b_cell_ne);

	\node [anchor=east,align=left,text=orange,xshift=-1em] at (0,0) {\textbf{Scalar}\\\textbf{Quantization}};

	\node [anchor=north, yshift=0em] at (\bCellLeftX,-\cbsize-1em) {Levels};
\end{scope}

\begin{scope}[on background layer]
	\node[
		fit=(scalar),        
		fill=orange!5,
		rounded corners=4pt,   
		inner sep=6pt          
	] (scalar_bg) {};
\end{scope}

\begin{scope}[x=\cbunit, y=\cbunit, shift={($(prequant.east|-encoder.east)+(2.5,0)$)}, local bounding box=postquant]

	\pgfmathsetmacro{\cbpitchX}{\cbsize + \cbgapX}
	\pgfmathsetmacro{\cbpitchY}{\cbsize + \cbgapY}

	\pgfmathsetmacro{\cbtotalH}{\cbrows * \cbsize + (\cbrows - 1) * \cbgapY}
	\pgfmathsetmacro{\cbbottomY}{\cbbaseY - \cbtotalH * 0.5}

	\pgfmathsetmacro{\cbinitX}{\cbbaseX}
	\xdef\cbcurX{\cbinitX}
	\def\cbcdotskey{cdots}

	\foreach \cbvals [count=\cbxi from 0] in {%
		{10, 50, 70, 30, 70, 50},%
		{90, 70, 20, 60, 0, 65},%
		cdots,%
		{90, 30, 50, 70, 30, 70}%
	} {
		\ifx\cbvals\cbcdotskey
		\pgfmathsetmacro{\cbcolCenterX}{\cbcurX + \cbcdotsPad + \cbsize * 0.5}
		\node[font=\small] at (\cbcolCenterX, \cbbaseY) {$\cdots$};

		\pgfmathsetmacro{\cbnextX}{\cbcurX + \cbpitchX + 2 * \cbcdotsPad}
		\xdef\cbcurX{\cbnextX}
		\else
		\pgfmathtruncatemacro{\cblabelNum}{\cbxi + 1}

		\foreach \cby [count=\cbyi from 0] in \cbvals {
			\pgfmathsetmacro{\cbgray}{5 + \cby * 0.95}
			\pgfmathsetmacro{\cellY}{\cbbottomY + \cbyi * \cbpitchY}

			\fill[black!\cbgray]
			(\cbcurX, \cellY)
			rectangle ++(\cbsize, \cbsize);
			\draw[black!20, ultra thin]
			(\cbcurX, \cellY)
			rectangle ++(\cbsize, \cbsize);

			\ifnum\cbxi=0
			\ifnum\cbyi=1
				\xdef\qOneTwoLeftX{\cbcurX}
				\pgfmathsetmacro{\tmpRightX}{\cbcurX + \cbsize}
				\xdef\qOneTwoRightX{\tmpRightX}
				\xdef\qOneTwoBottomY{\cellY}
				\pgfmathsetmacro{\tmpTopY}{\cellY + \cbsize}
				\xdef\qOneTwoTopY{\tmpTopY}
			\fi
			\fi
		}

		\ifnum\cbxi=1
			\xdef\qTwoLeftX{\cbcurX}
			\pgfmathsetmacro{\tmpRightX}{\cbcurX + \cbsize}
			\xdef\qTwoRightX{\tmpRightX}
			\xdef\qTwoBottomY{\cbbottomY}
			\pgfmathsetmacro{\tmpTopY}{\cbbottomY + \cbtotalH}
			\xdef\qTwoTopY{\tmpTopY}
		\fi

		\pgfmathsetmacro{\cbcolCenterX}{\cbcurX + \cbsize * 0.5}

		\node[
			anchor=north,
			yshift=-\cblabelGap,
			font=\small,
		] at (\cbcolCenterX, \cbbottomY) {%
			\ifnum\cbxi<2 $\mathbf{q}_{\cblabelNum}$\else $\mathbf{q}_{N}$\fi%
		};

		\pgfmathsetmacro{\cbnextX}{\cbcurX + \cbpitchX}
		\xdef\cbcurX{\cbnextX}
		\fi
	}

	\coordinate (q_1_2_sw) at (\qOneTwoLeftX, \qOneTwoBottomY);
	\coordinate (q_1_2_ne) at (\qOneTwoRightX, \qOneTwoTopY);

	\coordinate (q_2_1_sw) at (\qTwoLeftX, \qTwoBottomY);
	\coordinate (q_2_6_ne) at (\qTwoRightX, \qTwoTopY);
	\coordinate (q_2_6_nw) at (\qTwoRightX-\cbsize, \qTwoTopY);

	\draw[thick, color=orange] (q_1_2_sw) rectangle (q_1_2_ne);

	\draw[thick, color=blue] ($(q_2_1_sw)+(-\highlightPad,-\highlightPad)$) rectangle ($(q_2_6_ne)+(\highlightPad,\highlightPad)$);

	\node [anchor=north west, yshift=-1em, xshift=-0.0em] at (0.0,\cbbottomY) {Quantized};
\end{scope}

\begin{scope}[on background layer]
	\node[
		fit=(postquant),        
		fill=myGray,
		rounded corners=4pt,   
		inner sep=6pt          
	] (postquant_bg) {};
\end{scope}

\node[
	right=of {postquant_bg.east|-encoder.east},
	anchor=west,
	draw,
	fill=myGray,
	trapezium,
	shape border rotate=90,
	minimum width=0.125\columnwidth, 
	trapezium stretches=true,
	inner sep=0.5em] (decoder) {Decoder};

\node[right=of decoder] (output_img) {\includegraphics[width=0.125\columnwidth]{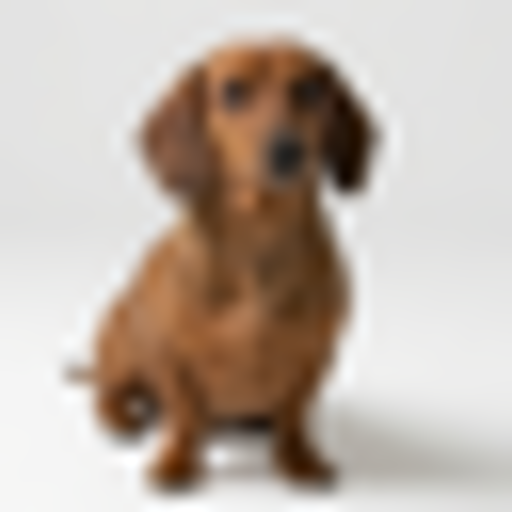}};
\node[above=0.25em of output_img.north,anchor=south] (output_ann) {Reconstruction};

\draw [-{Stealth},very thick] (input_img.east) -- (encoder.west);
\draw [-{Stealth},very thick] (encoder.east) -- (prequant_bg.west|-encoder.east);
\draw [-{Stealth},very thick] (postquant_bg.east|-encoder.east) -- (decoder.west);
\draw [-{Stealth},very thick] (decoder.east) -- (output_img.west);

\draw [-{Stealth},very thick,blue] (z_2_6_ne) -- (c_m_1_sw) node[midway, left, xshift=-.75em] {Find Closest};
\draw [-{Stealth},very thick,blue] (c_m_1_se) -- (q_2_6_nw) node[midway, right, xshift=.25em] {Copy};

\draw [-{Stealth}, very thick, orange] 
	(z_1_2_sw) .. controls ([xshift=-2em]prequant_bg.south west) .. 
	node[midway, left, xshift=-.5em] {Find Closest} (b_cell_nw);
\draw [-{Stealth},very thick,orange] (b_cell_ne) -- (q_1_2_sw) node[midway, right, xshift=0em, yshift=-1.25em] {Copy};
\end{tikzpicture}

%% file: tables/vqgan.tex
\begin{tabular}{lcrrrrrr}
\toprule
 & Vocab.\,Size & Code\,Use\,PPL\,($\uparrow$) & rFID\,($\downarrow$) & rIS\,($\uparrow$) & LPIPS\,($\downarrow$) & SSIM\,($\uparrow$) & PSNR\,($\uparrow$) \\
\midrule
FSQ & \multirow{1}{*}{$\scriptspace=0pt 64000=8^3{\times}5^3$} & 39107.26 & 5.69 & 154.56 & \underline{0.246} & \bftab 0.481 & \bftab 19.91 \\
\midrule
LFQ & \multirow{3}{*}{$65536=2^{16}$} & \underline{53390.31} & \underline{5.21} & \underline{159.88} & 0.248 & 0.469 & 19.49 \\
BSQ &  & \bftab 55337.42 & 6.76 & 141.98 & 0.271 & 0.449 & 18.68 \\
\bftab BBQ\,($p_{\text{flip}}=0.05$) &  & 43523.82 & \bftab 4.62 & \bftab 164.75 & \bftab 0.244 & \underline{0.472} & \underline{19.59} \\
\bottomrule
\end{tabular}

%% file: figs/norms.tex
\newcommand{\cubeunit}{1em}

\newcommand{\stepx}{0.6}  
\newcommand{\stepy}{0.35} 
\newcommand{\stepz}{0.7}  

\definecolor{topgray}{RGB}{235, 238, 242}
\definecolor{leftgray}{RGB}{210, 215, 220}
\definecolor{rightgray}{RGB}{185, 190, 195}

\definecolor{topblue}{RGB}{41, 128, 185}
\definecolor{leftblue}{RGB}{31, 105, 155}
\definecolor{rightblue}{RGB}{24, 82, 122}

\definecolor{topred}{RGB}{231, 76, 60}     
\definecolor{leftred}{RGB}{192, 57, 43}    
\definecolor{rightred}{RGB}{146, 43, 33}   

\definecolor{gridline}{RGB}{70, 75, 80}

\newcommand{\drawcube}[4]{%
    \begin{scope}[shift={(#1, #2)}]

        \foreach \c in {0,...,5} {%
            \foreach \h in {0,...,5} {%
                \pgfmathsetmacro{\isblue}{0}%
                \pgfmathsetmacro{\isred}{0}%
                \ifstrequal{#3}{batch}{\ifnum\c=0 \pgfmathsetmacro{\isblue}{1}\fi}{}%
                \ifstrequal{#3}{layer}{\pgfmathsetmacro{\isred}{1}}{}%
                \ifstrequal{#3}{instance}{\ifnum\c=0 \pgfmathsetmacro{\isblue}{1}\fi}{}%
                \ifstrequal{#3}{group}{\ifnum\c<2 \pgfmathsetmacro{\isred}{1}\fi}{}%
                \ifstrequal{#3}{transformer}{\ifnum\h=5 \pgfmathsetmacro{\isred}{1}\fi}{}%

                \pgfmathsetmacro{\xA}{- \stepx*\c}%
                \pgfmathsetmacro{\yA}{\stepy*\c + \stepz*\h}%
                \pgfmathsetmacro{\xB}{- \stepx*(\c+1)}%
                \pgfmathsetmacro{\yB}{\stepy*(\c+1) + \stepz*\h}%
                \pgfmathsetmacro{\xC}{- \stepx*(\c+1)}%
                \pgfmathsetmacro{\yC}{\stepy*(\c+1) + \stepz*(\h+1)}%
                \pgfmathsetmacro{\xD}{- \stepx*\c}%
                \pgfmathsetmacro{\yD}{\stepy*\c + \stepz*(\h+1)}%
                
                \ifnum\isblue=1
                    \filldraw[fill=leftblue, draw=gridline, line width=0.35pt] 
                        (\xA, \yA) -- (\xB, \yB) -- (\xC, \yC) -- (\xD, \yD) -- cycle;
                \else
                    \ifnum\isred=1
                        \filldraw[fill=leftred, draw=gridline, line width=0.35pt] 
                            (\xA, \yA) -- (\xB, \yB) -- (\xC, \yC) -- (\xD, \yD) -- cycle;
                    \else
                    \filldraw[fill=leftgray, draw=gridline, line width=0.35pt] 
                        (\xA, \yA) -- (\xB, \yB) -- (\xC, \yC) -- (\xD, \yD) -- cycle;
                    \fi
                \fi

                \ifnum\c=2
                    \ifnum\h=0
                        \coordinate (#3-c-axis-mid) at (\xB, \yB);
                    \fi
                \fi
                \ifnum\c=5
                    \ifnum\h=2
                        \coordinate (#3-left-mid) at (\xB, \yC);
                    \fi
                \fi

                \ifnum\c=0
                    \ifnum\h=0
                        \coordinate (#3-bottom-peak) at (\xA, \yA);
                    \fi
                \fi
            }%
        }%
        
        \foreach \n in {0,...,5} {%
            \foreach \h in {0,...,5} {%
                \pgfmathsetmacro{\isblue}{0}%
                \pgfmathsetmacro{\isred}{0}%
                \ifstrequal{#3}{batch}{\pgfmathsetmacro{\isblue}{1}}{}%
                \ifstrequal{#3}{layer}{\ifnum\n=0 \pgfmathsetmacro{\isred}{1}\fi}{}%
                \ifstrequal{#3}{instance}{\ifnum\n=0 \pgfmathsetmacro{\isblue}{1}\fi}{}%
                \ifstrequal{#3}{group}{\ifnum\n=0 \pgfmathsetmacro{\isred}{1}\fi}{}%
                \ifstrequal{#3}{transformer}{\ifnum\n=0 \ifnum\h=5 \pgfmathsetmacro{\isred}{1}\fi\fi}{}%

                \pgfmathsetmacro{\xA}{\stepx*\n}%
                \pgfmathsetmacro{\yA}{\stepy*\n + \stepz*\h}%
                \pgfmathsetmacro{\xB}{\stepx*(\n+1)}%
                \pgfmathsetmacro{\yB}{\stepy*(\n+1) + \stepz*\h}%
                \pgfmathsetmacro{\xC}{\stepx*(\n+1)}%
                \pgfmathsetmacro{\yC}{\stepy*(\n+1) + \stepz*(\h+1)}%
                \pgfmathsetmacro{\xD}{\stepx*\n}%
                \pgfmathsetmacro{\yD}{\stepy*\n + \stepz*(\h+1)}%
                
                \ifnum\isblue=1
                    \filldraw[fill=rightblue, draw=gridline, line width=0.35pt] 
                        (\xA, \yA) -- (\xB, \yB) -- (\xC, \yC) -- (\xD, \yD) -- cycle;
                \else
                    \ifnum\isred=1
                        \filldraw[fill=rightred, draw=gridline, line width=0.35pt] 
                            (\xA, \yA) -- (\xB, \yB) -- (\xC, \yC) -- (\xD, \yD) -- cycle;
                    \else
                    \filldraw[fill=rightgray, draw=gridline, line width=0.35pt] 
                        (\xA, \yA) -- (\xB, \yB) -- (\xC, \yC) -- (\xD, \yD) -- cycle;
                    \fi
                \fi

                \ifnum\n=2
                    \ifnum\h=0
                        \coordinate (#3-n-axis-mid) at (\xB, \yB);
                    \fi
                \fi
            }%
        }%

        \foreach \c in {0,...,5} {%
            \foreach \n in {0,...,5} {%
                \pgfmathsetmacro{\isblue}{0}%
                \pgfmathsetmacro{\isred}{0}%
                \ifstrequal{#3}{batch}{\ifnum\c=0 \pgfmathsetmacro{\isblue}{1}\fi}{}%
                \ifstrequal{#3}{layer}{\ifnum\n=0 \pgfmathsetmacro{\isred}{1}\fi}{}%
                \ifstrequal{#3}{instance}{\ifnum\c=0 \ifnum\n=0 \pgfmathsetmacro{\isblue}{1}\fi\fi}{}%
                \ifstrequal{#3}{group}{\ifnum\c<2 \ifnum\n=0 \pgfmathsetmacro{\isred}{1}\fi\fi}{}%
                \ifstrequal{#3}{transformer}{\ifnum\n=0 \pgfmathsetmacro{\isred}{1}\fi}{}%

                \pgfmathsetmacro{\xA}{- \stepx*\c + \stepx*\n}%
                \pgfmathsetmacro{\yA}{\stepy*\c + \stepy*\n + \stepz*6}%
                \pgfmathsetmacro{\xB}{- \stepx*(\c+1) + \stepx*\n}%
                \pgfmathsetmacro{\yB}{\stepy*(\c+1) + \stepy*\n + \stepz*6}%
                \pgfmathsetmacro{\xC}{- \stepx*(\c+1) + \stepx*(\n+1)}%
                \pgfmathsetmacro{\yC}{\stepy*(\c+1) + \stepy*(\n+1) + \stepz*6}%
                \pgfmathsetmacro{\xD}{- \stepx*\c + \stepx*(\n+1)}%
                \pgfmathsetmacro{\yD}{\stepy*\c + \stepy*(\n+1) + \stepz*6}%
                
                \ifnum\isblue=1
                    \filldraw[fill=topblue, draw=gridline, line width=0.35pt] 
                        (\xA, \yA) -- (\xB, \yB) -- (\xC, \yC) -- (\xD, \yD) -- cycle;
                \else
                    \ifnum\isred=1
                        \filldraw[fill=topred, draw=gridline, line width=0.35pt] 
                            (\xA, \yA) -- (\xB, \yB) -- (\xC, \yC) -- (\xD, \yD) -- cycle;
                    \else
                    \filldraw[fill=topgray, draw=gridline, line width=0.35pt] 
                        (\xA, \yA) -- (\xB, \yB) -- (\xC, \yC) -- (\xD, \yD) -- cycle;
                    \fi
                \fi

                \ifnum\c=5
                    \ifnum\n=5
                        \coordinate (#3-top-peak) at (\xC, \yC);
                    \fi
                \fi
            }%
        }%

        \ifstrequal{#3}{batch}{
        \node[font=\footnotesize, align=center, anchor=south, rotate=90, above=0.1em of #3-left-mid] {Position\\{\scriptsize(Height{\&}Width)}};
        \node[text=topred, font=\footnotesize, anchor=center, rotate=-31, below=0.1em of #3-c-axis-mid] {Channel};
        \node[font=\footnotesize, anchor=center, rotate=33, below=0.1em of #3-n-axis-mid, xshift=0.5em] {Batch};
        }{}
        \ifnumcomp{#2}{=}{0}{
        \node[align=center, anchor=south, above=0.1em of #3-top-peak] (#3-title) {#4};
        }{
        \node[align=center, anchor=north, below=0.1em of #3-bottom-peak] (#3-title) {#4};
        }

    \end{scope}
}

\begin{tikzpicture}[
    x=\cubeunit, y=\cubeunit
]

\drawcube{0}{0}{batch}{Batch Norm.}
\drawcube{7}{-6}{instance}{Instance Norm.}
\drawcube{14}{0}{layer}{Layer Norm. (CNN)}
\drawcube{21}{-6}{transformer}{Layer Norm. (RNN/Transformer)}
\drawcube{28}{0}{group}{Group Norm.}

\end{tikzpicture}